\documentclass{article}
\usepackage{iclr2027_conference,times}
\usepackage[hyphens]{url}
\usepackage{hyperref}
\hypersetup{colorlinks=true,citecolor=green!45!black,linkcolor=green!45!black,urlcolor=green!45!black}
\usepackage{graphicx}
\usepackage{placeins}
\usepackage{adjustbox}
\usepackage{booktabs}
\usepackage{xcolor}
\usepackage{colortbl}
\definecolor{oursblue}{RGB}{232,242,252}
\definecolor{metricbetter}{RGB}{40,105,94}
\definecolor{baselineblue}{RGB}{237,245,251}
\definecolor{baselinegray}{RGB}{245,244,241}
\usepackage{multirow}
\usepackage{amssymb}
\usepackage{amsmath}
\usepackage{fvextra}
\setcitestyle{citesep={,},yysep={,}}

\title{Diagnosing Target Preservation\\for Reliable MLLM-Based Referring\\Video Object Segmentation}
\iclrfinalcopy
\author{%
\makebox[0.485\textwidth][l]{Jiyuan Xu}\\
\normalfont\fontsize{8}{10}\selectfont School of Computing and Artificial Intelligence\\
\normalfont\fontsize{8}{10}\selectfont Shanghai University of Finance and Economics\\
\normalfont\fontsize{8}{10}\selectfont Shanghai, China\\
\small \texttt{jiyuanxu@stu.sufe.edu.cn}\\[-11pt]
\And
\makebox[0.495\textwidth][l]{Jiahao Nie}\\
\normalfont\fontsize{8}{10}\selectfont School of Information Technology and Artificial Intelligence\\
\normalfont\fontsize{8}{10}\selectfont Zhejiang University of Finance and Economics\\
\normalfont\fontsize{8}{10}\selectfont Hangzhou, China\\
\small \texttt{jhnie@hdu.edu.cn}\\[-11pt]
\AND
\makebox[0.485\textwidth][l]{Shuai Chen}\\
\normalfont\fontsize{8}{10}\selectfont School of Cyber Science and Engineering\\
\normalfont\fontsize{8}{10}\selectfont Huazhong University of Science and Technology\\
\normalfont\fontsize{8}{10}\selectfont Wuhan, China\\
\small \texttt{shuaichen@hust.edu.cn}
\And
\makebox[0.495\textwidth][l]{Shuting He\thanks{Corresponding author.}}\\
\normalfont\fontsize{8}{10}\selectfont School of Computing and Artificial Intelligence\\
\normalfont\fontsize{8}{10}\selectfont Shanghai University of Finance and Economics\\
\normalfont\fontsize{8}{10}\selectfont Shanghai, China\\
\small \texttt{shuting.he@sufe.edu.cn}
}
\hypersetup{pdftitle={Diagnosing Target Preservation for Reliable MLLM-Based Referring Video Object Segmentation},pdfauthor={Jiyuan Xu, Jiahao Nie, Shuai Chen, Shuting He}}
\newcommand{\jmetric}{\ensuremath{\mathcal{J}}}

\newcommand{\jfmetric}{\ensuremath{\mathcal{J}\&\mathcal{F}}}
\usepackage{needspace}
\usepackage{float}
\begin{document}
\arrayrulecolor{black}

\begingroup
\setlength{\tabcolsep}{1pt}
\renewcommand{\arraystretch}{.94}
\maketitle
\endgroup
\raggedbottom

\begin{abstract}
Referring video object segmentation requires identifying a language-specified target and preserving its identity throughout a video. However, mean segmentation accuracy alone provides limited insight into system reliability and the sources of failure. In this work, we investigate target preservation in a multimodal large language model-based pipeline by tracing frame-level proposals, reference masks, and propagated predictions. We find that reference errors often originate before mask generation, even when the target is visible in the selected frame, and that propagation failures can persist despite ground-truth initialization. We propose a modular framework that separates video-level target identification, single-frame reference formation, and video propagation. Support-aware control returns no candidates when visual evidence is insufficient, while conditional recovery revisits these queries with additional observations. Experiments on MeViS demonstrate competitive segmentation accuracy and computational efficiency, while design comparisons reveal trade-offs among output coverage, mask quality, and target-absent recall, highlighting the need to evaluate reliability beyond mean accuracy. Our code is available at {\hypersetup{urlcolor=green!45!black}\href{https://github.com/JasonStraka/ReliableRVOS}{JasonStraka/ReliableRVOS}}.
\end{abstract}

\begingroup
\setlength{\intextsep}{5pt plus 1pt minus 1pt}
\begin{figure}[!h]
\centering
\setlength{\parskip}{0pt}
\setlength{\abovecaptionskip}{3pt}
\includegraphics[width=0.96\textwidth]{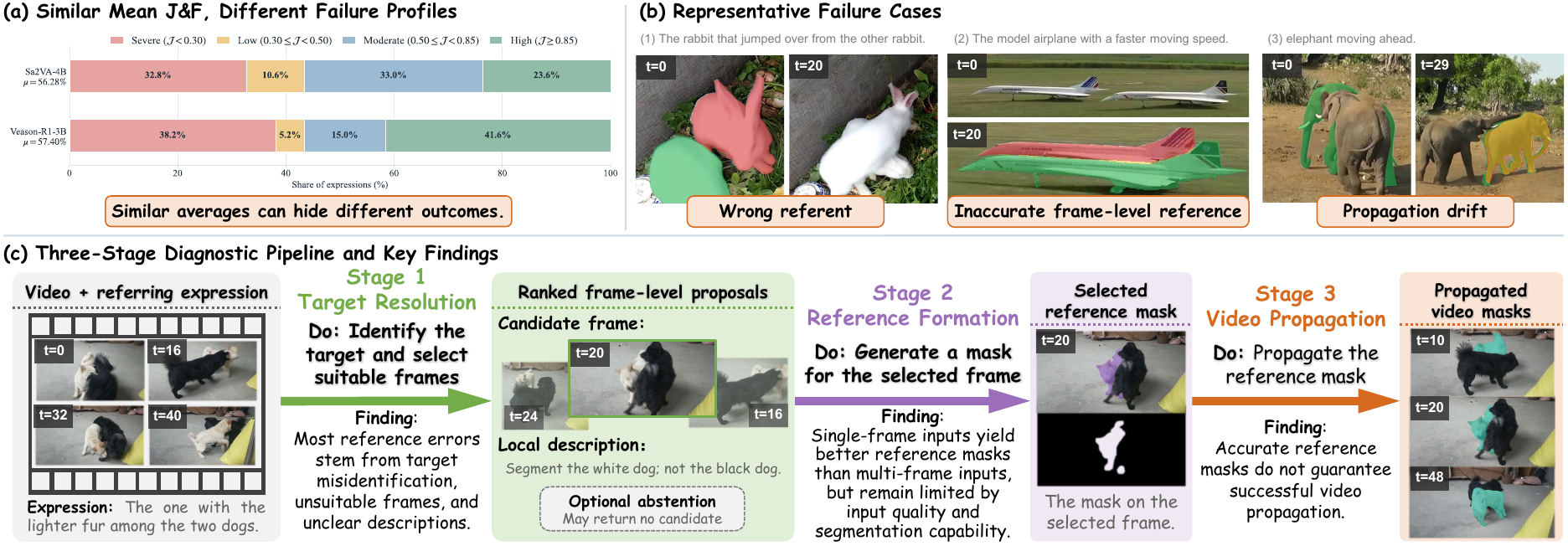}\par
\small\caption{\color{black}Diagnosing target preservation in referring video object segmentation. (a) Stacked bars show the proportions of expressions across video-level $\jmetric$ ranges for methods with similar mean \jfmetric{}, illustrating differences in their segmentation-quality distributions. (b) From left to right: wrong referent, inaccurate reference mask, and propagation drift. Green, red, and yellow indicate ground-truth-only, prediction-only, and overlapping regions. (c) Target resolution, reference formation, and video propagation, with their respective operations and diagnostic findings.}
\label{fig:overview}
\end{figure}
\endgroup

\section{Introduction}
Referring video object segmentation (RVOS) identifies and segments a target specified by a natural-language expression throughout a video. The expression may describe appearance, motion, interaction, cardinality, temporal order, or identity across disappearance and reappearance \citep{Ding_2023_ICCV_MeViS,Ding_2025_TPAMI_MeViSv2,Liang_2026_CVPR_LongRVOS,Yan_2024_VISA,Bai_2024_NeurIPS_VideoLISA}. The system must resolve these cues, maintain identity through temporal changes and interactions with similar instances, and \mbox{recognize target-absent frames.}

Existing RVOS methods connect language understanding to segmentation through different modeling and inference strategies. For example, conventional end-to-end models jointly process language and video features to predict target masks across frames \citep{Botach_2022_CVPR_MTTR,Wu_2022_CVPR_ReferFormer,Liang_2025_ICCV_ReferDINO}. Multimodal large language model (MLLM)-based segmentation models couple multimodal reasoning with mask prediction through learned segmentation interfaces \citep{Bai_2024_NeurIPS_VideoLISA,Yan_2024_VISA,Yuan_2025_Sa2VA}. Agentic RVOS systems coordinate MLLM reasoning, visual inspection, and segmentation tools to produce and refine predictions \citep{Jiang_2026_ReferAgent,Jin_2026_AgentRVOS}. Across these approaches, failures may include incorrect target identification, inaccurate masks, or loss of target identity over time, as illustrated in Fig.~\ref{fig:overview}(b). The mean \jfmetric{} score averages region similarity ($\jmetric$) and contour accuracy ($\mathcal F$). However, mean \(\mathcal{J}\&\mathcal{F}\) alone provides limited insight into these failure patterns, as illustrated in Fig.~\ref{fig:overview}(a), where systems with similar average scores exhibit different distributions of segmentation quality.

In this work, we assess RVOS reliability beyond mean accuracy by jointly examining segmentation-quality distributions, output coverage, and target-absent behavior. As shown in Fig.~\ref{fig:overview}(c), we trace candidate-frame selection, reference masks, and propagated predictions in a three-stage diagnostic pipeline to examine errors before and after propagation. An MLLM ranks candidate frames and describes the target in each frame. An image segmenter forms a reference mask for a selected frame, and a video model propagates it through the video. Manual attribution shows that most reference failures arise before mask generation, primarily from target misidentification, unsuitable reference frames, and unclear descriptions of the target in the selected frame. In the tested settings, generating reference masks from selected single frames yields better mask quality than directly supplying multiple frames to the segmenter. Matched ground-truth (GT) reference intervention quantifies the effect of reference initialization, while residual failures show that accurate initialization does not guarantee successful video propagation.

We propose a modular MLLM-based framework with specialized modules for video-level target resolution, single-frame reference formation, and video propagation. We further introduce support-aware control (SAC) to determine whether the available observations support generating a candidate, and conditional recovery that uses additional observations to revisit cases for which no candidate is initially generated. Comparisons with and without recovery characterize the trade-offs among output coverage, segmentation quality, and target-absent behavior. On MeViS, we compare our framework with representative end-to-end, MLLM-based, and agentic RVOS systems on the \texttt{valid\_u} split, and with Refer-Agent-9B and Sa2VA-4B on the disjoint \texttt{valid} split. These comparisons demonstrate competitive segmentation accuracy and computational efficiency. We further evaluate our framework on MeViSv2, Long-RVOS, ReVOS, and ReasonVOS, covering target-absent, long-horizon, dynamic-relation, and reasoning-oriented settings. Our main contributions are as follows:

\begin{itemize}
    \item We analyze target preservation in a modular MLLM-based RVOS framework, using manual attribution to identify sources of reference errors and GT-reference intervention to quantify initialization effects and residual propagation failures.

    \item We propose a modular RVOS framework that connects video-level target resolution, single-frame reference formation, and video propagation through frame-local descriptions and reference masks, and incorporates SAC and conditional recovery.

    \item We jointly evaluate segmentation-quality distributions, output coverage, and target-absent behavior, and examine how design choices and inference budgets affect these outcomes and computational cost.
\end{itemize}

\section{Related Work}

\paragraph{RVOS Models.}\leavevmode{}
Conventional end-to-end RVOS models jointly process language and video features to predict target masks across frames \citep{Botach_2022_CVPR_MTTR,Wu_2022_CVPR_ReferFormer,Liang_2025_ICCV_ReferDINO}. Recent methods connect MLLMs to image or video segmenters through mask tokens, visual prompts, or persistent object states \citep{Lai_2024_CVPR_LISA,Bai_2024_NeurIPS_VideoLISA,Yan_2024_VISA,Munasinghe_2025_CVPR_VideoGLaMM,Yuan_2025_Sa2VA,Gong_2025_CVPR_VRSHQ,Lin_2025_CVPR_GLUS}. Most existing evaluations focus on final video masks, making it difficult to distinguish errors in target identification from those introduced during segmentation.

\paragraph{Modular and Agentic RVOS.}\leavevmode{}
Long and ambiguous videos motivate temporal retrieval, event reasoning, and iterative tool use \citep{Lin_2025_TemporalPrompting,Li_2026_Qwen3VLEmbedding,Kao_2025_ThinkVideo,Xu_2025_EventRR,Jin_2026_AgentRVOS,Tran_2025_AgenticVOS}. Modular methods such as FindTrack separate target identification from mask propagation \citep{Cho_2025_ICCVW_FindTrack}. Agentic MLLM-based systems coordinate reasoning and segmentation tools: AgentRVOS reasons over object tracks, while Refer-Agent iteratively verifies and refines intermediate predictions \citep{Jin_2026_AgentRVOS,Jiang_2026_ReferAgent}. VideoSEG-O3 uses multi-turn reinforcement learning to gather and verify video evidence \citep{Dai_2026_VideoSEGO3}. Negative video-text pairs have also been studied for mismatched references \citep{Li_2023_ICCV_RobustRVOS}, highlighting the importance of evidence for distinguishing the referred instance from similar objects.

\paragraph{Reference Formation and Video Propagation.}\leavevmode{}
Promptable segmenters convert points, boxes, language, or mask tokens into spatial predictions \citep{Kirillov_2023_SAM,Ravi_2024_SAM2,Cuttano_2025_CVPR_SAMWISE,Zhou_2026_CVPR_SAMTok,Rong_2025_MPGSAM2}. Memory-based and promptable video models then propagate a reference state through occlusion, deformation, and reappearance \citep{Cheng_2022_ECCV_XMem,Ravi_2024_SAM2,Carion_2025_SAM3}. The reference mask specifies the object regions that the video model will propagate.

\section{Diagnosing Target Preservation}
\suppressfloats[t]
\label{sec:diagnosis}

\subsection{Controlled Analysis Setup}
\label{sec:reliability_analysis}

As illustrated in Fig.~\ref{fig:overview}(c), given a video $V=(I_1,\ldots,I_T)$ and a referring expression $q$, we trace the target through three stages:
\begin{equation}
(V,q)\xrightarrow{R}\mathcal{C}\xrightarrow{G}(t^*,\tilde m_{t^*})\xrightarrow{P}\hat M_{1:T}.
\label{eq:pipeline}
\end{equation}
Here, target resolution $R$ identifies the referred object and returns a ranked set of frame-level proposals, $\mathcal{C}=((t_k,\tilde q_k))_{k=1}^{K}$, each specifying a candidate frame index $t_k$ and its frame-local description $\tilde q_k$. Reference formation $G$ generates a reference mask $\tilde m_{t^*}$ on the selected frame $I_{t^*}$, and video propagation $P$ uses this mask to generate predictions $\hat M_{1:T}$ throughout the video.

We define \emph{target preservation} as retaining the identity, relation, cardinality, and scope specified by $q$. We evaluate it at two stages: reference-mask IoU measures the quality of the generated mask on the selected frame, while final video \jfmetric{} measures segmentation quality after propagation. An \emph{accurate reference} has frame-level $\jmetric \geq 0.5$, a threshold used only for evaluation. Proposal coverage denotes the fraction of all video-expression pairs for which at least one candidate frame is returned. Accurate-reference rates use all video-expression pairs as the denominator: stage-wise analysis evaluates the selected reference, whereas proposal-policy comparisons count any candidate meeting the IoU threshold. In the stage-wise analysis, local reference quality is averaged over selected masks.

The diagnostic analysis uses Qwen3-VL-4B \citep{Bai_2025_Qwen3VL} to identify the referred object and select candidate frames with frame-local descriptions, frozen SAMTok \citep{Zhou_2026_CVPR_SAMTok} to generate reference masks, and frozen SAM3 \citep{Carion_2025_SAM3} to propagate them through the video. The MLLM returns up to three ranked frame-level proposals. For stage-wise analysis, only the highest-ranked candidate with a generated reference mask is propagated. For the GT-reference intervention, we replace the predicted mask with its GT mask on the same selected frame whenever the target is visible, keeping frame selection, video input, and propagation configuration fixed.

\Needspace{5\baselineskip}
\subsection{Reference Formation and Propagation Failures}

\begin{figure}[t]
\centering
\setlength{\abovecaptionskip}{5pt}
\setlength{\parskip}{0pt}
\includegraphics[width=\textwidth,trim=0 1bp 0 0,clip]{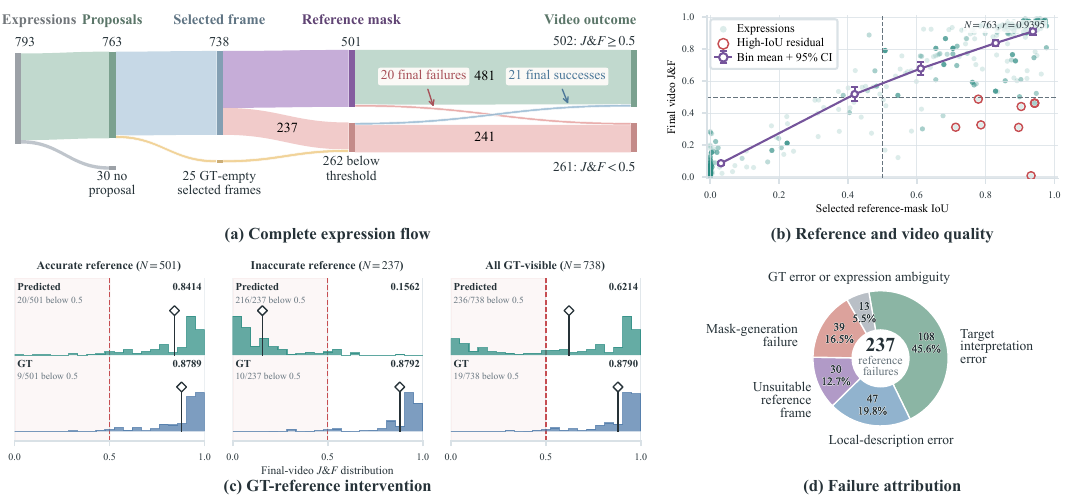}
\par
\caption{\color{black}Stage-wise diagnosis of target preservation. (a) Flow of video-expression pairs through candidate generation, reference formation, and propagation. The 25 selected frames with empty ground-truth masks are marked as GT-empty. (b) Selected reference-mask IoU versus final video \jfmetric{}, with binned means and bootstrap 95\% confidence intervals. (c) Matched GT-reference intervention on accurate, inaccurate, and all target-visible references. Distributions show final video \jfmetric{} before and after GT initialization. Diamonds indicate means, and the dashed line marks the $0.5$ threshold. (d) Manual attribution of the 237 inaccurate references. These panels identify where reference errors arise and quantify their impact on video propagation.}
\label{fig:diagnostics}
\end{figure}

\paragraph{Failures before propagation.}
We conduct the stage-wise analysis on the MeViS \texttt{valid\_u} development split \citep{Ding_2023_ICCV_MeViS}, which contains 793 video-expression pairs. As shown in Fig.~\ref{fig:diagnostics}(a), the MLLM returns candidate frames for 763 expressions. The selected frame contains the target in 738 cases, of which 501 produce reference masks with local $\jmetric \geq 0.5$. Among the 262 selected frames whose references do not meet the local-IoU threshold, 25 correspond to GT-empty frames, while the remaining 237 contain the target but yield inaccurate reference masks. As illustrated in Fig.~\ref{fig:diagnostics}(d), manual attribution shows that errors in identifying the referred object and describing it in the selected frame account for $65.4\%$ of the 237 failures, while mask-generation errors account for $16.5\%$. The remaining failures involve frame selection or annotation and expression ambiguity.

\paragraph{Reference quality.}
As shown in Fig.~\ref{fig:diagnostics}(b), reference-mask IoU is strongly associated with final video \jfmetric{}. Among the 501 accurate references, 481 retain final $\jfmetric \geq 0.5$. Conversely, 21 of these 262 below-threshold cases still produce successful video predictions, while 241 remain below the threshold. Meanwhile, 20 accurate references fail after propagation. These results show that propagation can recover from inaccurate references but can also degrade accurate ones. Reference quality is therefore an important indicator of final video quality, but does not fully determine it.

\paragraph{Effect of reference initialization.}\label{sec:expanded-intervention}
To examine the effect of reference initialization, we replace predicted reference masks with GT masks on all 738 selected frames containing the target, while keeping frame selection, video input, and propagation configuration unchanged. As shown in Fig.~\ref{fig:diagnostics}(c), mean final \jfmetric{} increases from $0.6214$ to $0.8790$, and the number of predictions below $0.5$ decreases from 236 to 19. The improvement is concentrated in expressions with inaccurate predicted references, while replacing already accurate references yields a smaller gain. Nevertheless, some failures persist even with GT initialization, showing that accurate reference masks do not guarantee successful video propagation. Reference-mask errors can originate in both target resolution and mask generation, whose combined effect is measured at the input to propagation by the matched intervention. The 237 target-visible reference failures and the 20 failures following accurate references describe different subsets of the diagnostic flow.

\Needspace{8\baselineskip}
\setlength{\parskip}{3.5pt plus 1pt minus 1pt}
\section{Reliability-Oriented Framework}
\label{sec:method}
Our framework connects video-level target resolution to single-frame reference formation through frame-local descriptions and initializes video propagation with the resulting reference masks. Section~\ref{sec:diagnosis} examines a single-reference configuration of this framework, while Section~\ref{sec:experiments} evaluates its interface choices, proposal control, and recovery. We further introduce SAC to determine whether sampled observations support generating a candidate, and conditional recovery to revisit expressions without an initial candidate using additional observations.

\subsection{Video-Level Target Resolution}
\label{sec:target_identification}
Expressions may identify a target through motion or relations that require observations across multiple frames. We therefore resolve the target at the video level and translate the expression into concise frame-local descriptions tied to selected frames. Qwen3-VL-4B \citep{Bai_2025_Qwen3VL} takes the expression and sampled frames as input and generates ranked frame-level proposals. We use at most three proposals:
\begin{samepage}
\begin{equation}
\mathcal{C}=((t_k,\tilde q_k))_{k=1}^{K},\qquad K\leq3,
\end{equation}
where $t_k$ is a candidate frame index and $\tilde q_k$ describes the target in that frame, with candidate order specifying selection priority. Each description is expected to preserve the target identity, relations, cardinality, and scope specified by the original expression.
\end{samepage}

\subsection{Reference Formation and Video Propagation}
\label{sec:reference_generation}
Frozen SAMTok \citep{Zhou_2026_CVPR_SAMTok} generates each reference mask independently from a selected frame and its description:
\begin{equation}
\tilde m_{t_k}=G(I_{t_k},\tilde q_k).
\end{equation}

\label{sec:mask_propagation}
We initialize frozen SAM3 \citep{Carion_2025_SAM3} with the generated reference masks. SAM3 propagates each reference mask through the video without reinterpreting the original expression. Up to three references associated with the same expression are maintained as separate object tracks in a shared inference state, and their predictions are combined by taking the union in each frame.

\subsection{SAC and Conditional Recovery}
When sampled observations provide insufficient evidence to distinguish the referred instance, an MLLM may still generate candidates based on visual resemblance, leading to unsupported target predictions. We therefore adapt the MLLM with low-rank adaptation (LoRA) \citep{Hu_2022_ICLR_LoRA} to implement SAC, which assesses whether the sampled observations support identifying the referred target before candidate generation. When the evidence is judged insufficient, SAC returns no candidates. This decision precedes reference-mask generation and does not directly assess mask quality or subsequent propagation. The MLLM is trained on 20,000 examples exclusively from the MeViS and Long-RVOS training splits, with a 2:1:1 mixture of cases where the target is visible in the designated frame, visible in other sampled frames but absent from the designated frame, or absent from all sampled observations. The training targets supervise target visibility in the sampled observations and designated frame, while the vision tower, SAMTok, and SAM3 remain frozen. To avoid permanently excluding expressions without an initial candidate, conditional recovery repeats proposal generation with resampled observations while retaining predictions from the first pass. We evaluate SAC-only and SAC + recovery separately in Table~\ref{tab:operating-modes}(a). The latter is used for the main MeViS \texttt{valid\_u} evaluation.

\section{Experiments}
\label{sec:experiments}

\paragraph{Experimental Setup.}\label{sec:experimental-setup} We use MeViS \texttt{valid\_u} for framework development and diagnostic analyses, including prompt design, routing rules, and configuration choices. We additionally evaluate on the disjoint MeViS \texttt{valid} split, comprising 140 videos and 2,236 expressions with no video or expression overlap with \texttt{valid\_u}. MeViSv2 includes more temporally diverse and target-absent cases \citep{Ding_2025_TPAMI_MeViSv2}, while Long-RVOS evaluates identity preservation through disappearance and reappearance \citep{Liang_2026_CVPR_LongRVOS}. ReVOS and ReasonVOS provide zero-shot evaluations of dynamic relations and reasoning-oriented disambiguation, respectively \citep{Yan_2024_VISA,Bai_2024_NeurIPS_VideoLISA}. The MLLM used for SAC is trained exclusively on the MeViS and Long-RVOS training splits. On MeViS \texttt{valid\_u}, we compare VideoLISA-3.8B \citep{Bai_2024_NeurIPS_VideoLISA}, DsHmp \citep{He_2024_DsHmp}, Sa2VA-1B/4B \citep{Yuan_2025_Sa2VA}, Veason-R1-3B \citep{Gong_2025_VeasonR1}, and Refer-Agent-9B \citep{Jiang_2026_ReferAgent}, using public checkpoints or predictions evaluated with the same evaluator. Inference runs on an NVIDIA RTX PRO 6000D. GPU-hours denote aggregate device time.

\begin{table}[!b]
\centering
\setlength{\abovecaptionskip}{5pt}
\setlength{\parskip}{0pt}
\caption{\color{black}Outcome profiles on MeViS \texttt{valid\_u}. Quality distributions, target-absent recall, and aggregate GPU-hours complement full-set mean \jfmetric{}.}
\label{tab:reliability}
\small
\setlength{\tabcolsep}{2.2pt}
\begin{adjustbox}{max width=\textwidth}
\begin{tabular}{lcrrrrrrrrrr}
\toprule
& \textbf{Reasoner} & \multicolumn{2}{c}{\textbf{Mean}} & \multicolumn{1}{c}{\textbf{Median}} & \multicolumn{3}{c}{\textbf{High-\jmetric{}}} & \multicolumn{2}{c}{\textbf{Low-\jmetric{}}} & \multicolumn{1}{c}{\textbf{Absent}} & \multicolumn{1}{c}{\textbf{Inference}} \\
\cmidrule(lr){3-4}\cmidrule(lr){6-8}\cmidrule(lr){9-10}
\multirow{-2}{*}{\textbf{System}} & \textbf{params} & \textbf{\jmetric{} $\uparrow$} & \textbf{\jfmetric{} $\uparrow$} & \textbf{\jfmetric{} $\uparrow$} & \textbf{@70 $\uparrow$} & \textbf{@85 $\uparrow$} & \textbf{@90 $\uparrow$} & \textbf{@30 $\downarrow$} & \textbf{@50 $\downarrow$} & \textbf{Recall $\uparrow$} & \textbf{GPU-h $\downarrow$} \\
\midrule
VideoLISA & 3.8B & 0.1576 & 0.2346 & 0.1450 & 0.0530 & 0.0164 & 0.0151 & 0.7945 & 0.8600 & 0.0090 & 4.59 \\
DsHmp & 0.2B & 0.4787 & 0.5410 & 0.5294 & 0.2711 & 0.1614 & 0.1311 & 0.3077 & 0.5624 & 0.1149 & 1.65 \\
Sa2VA & 1B & 0.4889 & 0.5411 & 0.5978 & 0.3859 & 0.2068 & 0.1311 & 0.3594 & 0.4855 & 0.1283 & 1.10 \\
Sa2VA & 4B & 0.5108 & 0.5628 & 0.6615 & 0.4073 & 0.2358 & 0.1185 & 0.3279 & 0.4338 & 0.2864 & 1.15 \\
Veason-R1 & 3B & 0.5313 & 0.5740 & 0.7796 & 0.5120 & \textbf{0.4161} & \underline{0.3153} & 0.3821 & 0.4338 & 0.3489 & 2.95 \\
Refer-Agent & 9B & \underline{0.5850} & \textbf{0.6289} & \textbf{0.7929} & \underline{0.5511} & 0.4073 & 0.3102 & \underline{0.2900} & \underline{0.3556} & \underline{0.4974} & 40.66 \\
\rowcolor{oursblue}
\textbf{Ours} & 4B & \textbf{0.5891} & \underline{0.6272} & \underline{0.7876} & \textbf{0.5523} & \underline{0.4111} & \textbf{0.3228} & \textbf{0.2774} & \textbf{0.3430} & \textbf{0.5696} & 12.38 \\
\midrule
\rowcolor{oursblue}
\textbf{Ours (Base)}$^{\dagger}$ & 30B-A3B & \textcolor{metricbetter}{0.6209} & \textcolor{metricbetter}{0.6669} & \textcolor{metricbetter}{0.7991} & 0.5485 & \textcolor{metricbetter}{0.4224} & 0.3190 & \textcolor{metricbetter}{0.2371} & \textcolor{metricbetter}{0.3153} & 0.4581 & 13.37 \\
\bottomrule
\end{tabular}
\end{adjustbox}
\vspace{1pt}

\parbox{\linewidth}{\scriptsize\raggedright Best and second-best outcome values in the upper block are bold and underlined, respectively. Green values improve on the 4B framework. GPU-hours is total GPU time. $\dagger$ 30B-A3B Base with 32 uniformly sampled frames, without SAC or recovery.}
\end{table}

\Needspace{5\baselineskip}
\paragraph{Inference protocol.} For the main MeViS \texttt{valid\_u} evaluation, the 4B framework uses 32 uniformly sampled frames in the initial pass. For expressions without an initial candidate, conditional recovery uses 32 frames sampled according to expression-to-clip relevance scores and 32 uniformly sampled frames, with duplicate indices removed (Appendix~\ref{sec:inference-details}). Proposal settings are detailed in Appendix~\ref{sec:proposal-prompts}.

\Needspace{5\baselineskip}
\subsection{End-to-End Accuracy and Reliability}
\label{sec:end-to-end-profiles}

\begin{figure}[!t]
\centering
\setlength{\parskip}{0pt}
\setlength{\abovecaptionskip}{3pt}
\includegraphics[width=\textwidth]{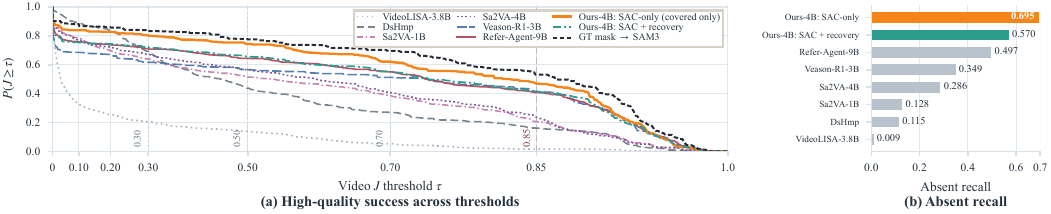}\par
\caption{\color{black}End-to-end outcome profiles on MeViS \texttt{valid\_u}. (a) Fractions of expressions reaching video-level $\jmetric$ thresholds, including SAC-only on covered outputs. Nonuniform threshold spacing expands the high-quality region. The separate GT-reference control uses GT masks at Qwen-selected Rank-1 frames for 659 expressions and empty predictions for 134. (b) Native target-absent recall across methods.}
\label{fig:ecdf}
\end{figure}

Figure~\ref{fig:ecdf} compares the end-to-end outcome profiles of different systems on MeViS \texttt{valid\_u}. As shown in Fig.~\ref{fig:ecdf}(a), systems with similar mean \jfmetric{} exhibit different distributions of video-level $\jmetric$, particularly in their high-quality success rates and low-quality failure tails. The covered-output curve for SAC-only excludes expressions without predictions and should therefore be interpreted together with its output coverage. Fig.~\ref{fig:ecdf}(b) further compares native target-absent recall, revealing differences in how systems handle frames without a target.

\paragraph{Outcome measures.} Table~\ref{tab:reliability} reports mean $\jmetric$ and \jfmetric{}, median \jfmetric{}, and High-$\jmetric$@70/85/90 and Low-$\jmetric$@30/50. High-$\jmetric$@$\tau$ and Low-$\jmetric$@$\tau$ denote the fractions of expressions with video-level $\jmetric$ at least and below $\tau$, respectively, measuring high-quality success and the low-quality failure tail. We additionally report full-set and covered \jfmetric{}, output coverage, native target-absent recall, and GT-visible non-empty rate. Output coverage is the fraction of expressions for which the system produces a video prediction. It indicates how broadly the reported covered quality applies across the evaluation set. GT-visible non-empty rate averages, over expressions, the fraction of target-visible frames receiving non-empty predictions. Missing outputs are retained as empty predictions. Native target-absent recall macro-averages, over expressions containing GT-empty frames, the fraction of those frames assigned empty predictions. We also report tIoU and vIoU under the Long-RVOS protocol \citep{Liang_2026_CVPR_LongRVOS} and aggregate GPU-hours.

\paragraph{End-to-end outcome profiles.} On MeViS \texttt{valid\_u}, our 4B framework achieves mean \jfmetric{} $0.6272$, close to Refer-Agent-9B ($0.6289$), with lower GPU time ($12.38$ vs.\ $40.66$ GPU-hours). High-$\jmetric$@90 is numerically higher ($0.3228$ vs.\ $0.3102$), with a paired video-clustered 95\% CI of $[-4.28,7.12]$ percentage points for the difference. Our framework also has a lower Low-$\jmetric$@30 rate ($0.2774$ vs.\ $0.2900$) and higher native target-absent recall ($0.5696$ vs.\ $0.4974$), illustrating the different outcome profiles behind similar means.

\begin{table}[!t]
\centering
\setlength{\abovecaptionskip}{5pt}
\setlength{\parskip}{0pt}
\caption{\color{black}Output coverage, accurate-reference rate, and video-mask quality across benchmarks.}
\label{tab:capabilities}
\footnotesize
\setlength{\tabcolsep}{2pt}
\begin{tabular}{@{}lllrrrrrrrr@{}}
\toprule
\textbf{Capability} & \textbf{Benchmark} & \textbf{Split / subset} & \textbf{$N$} & \textbf{\shortstack{Output\\cov.}} & \textbf{\shortstack{Acc.\\ref.}} & \textbf{\shortstack{Full-set\\\jfmetric{}}} & \textbf{\shortstack{Cov.\\\jfmetric{}}} & \textbf{tIoU} & \textbf{vIoU} & \textbf{\shortstack{Abs.\\rec.}} \\
\midrule
 & & \texttt{valid\_u} & 793 & 89.79\% & -- & 0.6272 & 0.6748 & 0.8643 & 0.5696 & 0.5696 \\
& & \texttt{valid} & 2236 & 73.17\% & -- & 0.5485 & -- & -- & -- & - \\
\rowcolor{baselineblue}
\cellcolor{white} & \cellcolor{white} & \multicolumn{2}{l}{\scriptsize $\hookrightarrow$\ Sa2VA-4B} & \multicolumn{2}{c}{\scriptsize GPU-h: $0.26\times$} & \scriptsize 0.4746 & \scriptsize -- & \scriptsize -- & \scriptsize -- & \scriptsize - \\
\rowcolor{baselinegray}
\cellcolor{white}\multirow{-4}{*}{Reliability} & \cellcolor{white}\multirow{-4}{*}{MeViS} & \multicolumn{2}{l}{\scriptsize $\hookrightarrow$\ Refer-Agent-9B} & \multicolumn{2}{c}{\scriptsize GPU-h: $10.82\times$} & \scriptsize 0.5374 & \scriptsize -- & \scriptsize -- & \scriptsize -- & \scriptsize - \\
 & & \texttt{valid\_u} & 907 & 85.78\% & 58.88\% & 0.6179 & 0.6579 & 0.8491 & 0.5602 & 0.6159 \\
\rowcolor{baselinegray}
\cellcolor{white}\multirow{-2}{*}{Absence} & \cellcolor{white}\multirow{-2}{*}{MeViSv2} & \multicolumn{2}{l}{\scriptsize $\hookrightarrow$\ Refer-Agent-9B} & \multicolumn{2}{c}{\scriptsize GPU-h: $7.26\times$} & \scriptsize 0.5851 & \scriptsize -- & \scriptsize 0.9029 & \scriptsize 0.5350 & \scriptsize 0.3969 \\
\multirow{4}{*}{Long horizon} & \multirow{4}{*}{\shortstack[l]{Long-RVOS\\(test)}} & static & 914 & 80.20\% & 67.72\% & 0.6897 & 0.7618 & 0.6953 & 0.5434 & 0.7351 \\
& & dynamic & 847 & 65.53\% & 50.65\% & 0.5742 & 0.7079 & 0.5546 & 0.4113 & 0.7511 \\
& & hybrid & 880 & 68.52\% & 54.09\% & 0.6187 & 0.7325 & 0.5908 & 0.4445 & 0.7651 \\
& & overall & 2641 & 71.60\% & 57.71\% & 0.6290 & 0.7366 & 0.6154 & 0.4681 & 0.7502 \\
\begin{tabular}[c]{@{}l@{}}Dynamic\\relations\end{tabular} & ReVOS & \texttt{valid} & 5822 & 65.84\% & 45.81\% & 0.5250 & 0.6864 & 0.6585 & 0.4489 & 0.7886 \\
Reasoning & ReasonVOS & \texttt{valid} & 458 & 75.98\% & 60.26\% & 0.5870 & 0.7251 & 0.7131 & 0.5111 & 0.7384 \\
\bottomrule
\end{tabular}
\par\vspace{2pt}{\fontsize{7}{8}\selectfont Acc. ref. denotes accurate-reference rate. The single-reference diagnostic accurate-reference rate is reported in Section~\ref{sec:diagnosis} and Fig.~\ref{fig:diagnostics}. Long-RVOS uses one reference. ReVOS and ReasonVOS are evaluated zero-shot. GPU-hour ratios are relative to our framework on MeViS \texttt{valid}.\par}
\end{table}

\paragraph{Cross-dataset evaluation.}\leavevmode{} On the disjoint MeViS \texttt{valid} split, our framework achieves full-set \jfmetric{} of $0.5485$ at $73.17\%$ output coverage, compared with $0.5374$ for Refer-Agent-9B and $0.4746$ for Sa2VA-4B (Table~\ref{tab:capabilities}). All 2236 expressions are included in full-set evaluation. The reported \texttt{valid} configuration uses 32 uniformly sampled observations and one reference (Appendix~\ref{sec:cost-accounting}, Table~\ref{tab:app-runtime}(b)). Across the remaining benchmarks, the gap between covered and full-set \jfmetric{} is $0.0400$ on MeViSv2 and grows to $0.1337$, $0.1614$, and $0.1381$ on dynamic Long-RVOS, ReVOS, and ReasonVOS. The larger gaps show the increasing importance of output coverage for long-horizon and reasoning-dependent expressions. Appendix Table~\ref{tab:dataset-characteristics} summarizes the characteristics of these benchmark splits.

\Needspace{6\baselineskip}
\subsection{Evaluation of Framework Design}
\label{sec:design-comparisons}

\begin{table}[!t]
\centering
\setlength{\abovecaptionskip}{5pt}
\setlength{\parskip}{0pt}
\caption{\color{black}Direct and evidence-first proposal policies under matched components and observations.}
\label{tab:proposal-representation}
\footnotesize
\setlength{\tabcolsep}{5pt}
\begin{tabular}{lcccc}
\toprule
\textbf{Proposal policy} &
\textbf{Prop. cov.} &
\textbf{GT vis.} &
\textbf{Local \jfmetric{}} &
\textbf{Acc. ref.} \\
\midrule
Direct & 96.22\% & 96.72\% & 0.6276 & 63.18\% \\
Evidence-first & 87.39\% & 94.81\% & 0.6191 & 56.75\% \\
\bottomrule
\end{tabular}
\par\vspace{2pt}{\scriptsize Acc. ref.: at least one candidate reaches $\jmetric\geq0.5$, over all expressions. Local \jfmetric{} and GT visibility use the selected reference. GT visibility conditions on proposed expressions.}
\end{table}

\paragraph{Proposal policies.} The direct policy selects candidate frames from sampled observations, whereas the evidence-first policy first reasons about target scope and distinguishing temporal evidence before selecting frames. Under matched components and observations, the direct policy achieves higher proposal coverage ($96.22\%$ vs.\ $87.39\%$), conditional local \jfmetric{} ($0.6276$ vs.\ $0.6191$), and all-query accurate-reference rate ($63.18\%$ vs.\ $56.75\%$), as shown in Table~\ref{tab:proposal-representation}. This comparison evaluates the complete proposal policies, including their respective instructions and output structures.

\paragraph{Reference-formation inputs.} We test whether additional temporal context improves spatial reference formation by fixing the evidence-first proposals and varying only the reference-generator input. Frame-local descriptions improve the moderate multi-image setting by $0.0195$ \jfmetric{}, yet both multi-image variants remain below single-frame reference formation, as shown in Table~\ref{tab:mask-input}. At high visual load, mask-generation rate, defined as the fraction of inputs yielding a mask, falls below $56\%$ and local quality decreases. Additional context therefore does not necessarily improve spatial masks, supporting single-frame reference formation within the tested observation and pixel budgets.

\setlength{\parskip}{.5pc}
\begin{table}[!t]
\centering
\caption{\color{black}Multi-frame inputs lower mask quality and often yield no mask at high visual load.}
\label{tab:mask-input}
\footnotesize
\setlength{\tabcolsep}{3.0pt}
\begin{tabular}{lllrrr}
\toprule
\textbf{Reference input} & \textbf{Context} & \textbf{Prompt} & \textbf{Gen. rate $\uparrow$} & \textbf{Local \jfmetric{} $\uparrow$} & \textbf{Local \jmetric{}$\geq0.5$ $\uparrow$} \\
\midrule
Selected image & None & Local description & 100.00\% & 0.6191 & 64.94\% \\
Multi-image (262k px/image)& 25--59 & Expression & 98.99\% & 0.5156 & 51.95\% \\
Multi-image (262k px/image) & 25--59 & Local description & 94.95\% & 0.5351 & 54.98\% \\
Multi-image (590k px/image) & 25--59 & Expression & 55.27\% & 0.3378 & 34.49\% \\
Multi-image (590k px/image) & 25--59 & Local description & 46.61\% & 0.3069 & 30.59\% \\
\bottomrule
\end{tabular}
\par\vspace{1pt}{\scriptsize Rates use all 693 expressions with evidence-first proposals. Context excludes the repeated target image.}
\end{table}

\paragraph{Spatial reference interface.} To evaluate the spatial initialization interface, we compare reference masks with candidate-local boxes and points on the same 566 expressions, fixing candidate frames and SAM3. Mask initialization achieves mean \jfmetric{} $0.6667$, compared with $0.5130$ for boxes and points, while native target-absent recall rises from $0.1944$ to $0.5221$. This comparison supports explicitly forming a reference mask before video propagation.

\begin{table}[!t]
\centering
\caption{\color{black}Proposal control and recovery on MeViS \texttt{valid\_u}. (a) SAC-only and SAC + recovery configurations. (b) Matched Base/SAC $\times$ Recovery comparison under a fixed presence-checked prompt.}
\label{tab:operating-modes}
\footnotesize
\setlength{\tabcolsep}{4pt}
\begin{tabular}{@{}lrrrrr@{}}
\toprule
\textbf{Configuration} & \textbf{Output cov.} & \textbf{Full-set \jfmetric{}} & \textbf{Cov. \jfmetric{}} & \textbf{Vis. non-empty} & \textbf{Abs. rec.} \\
\midrule
\multicolumn{6}{@{}l}{\textbf{\color{black}(a) SAC-only and SAC + recovery}} \\
SAC-only & 71.37\% & 0.5331 & 0.7009 & 0.7055 & 0.6946 \\
SAC + recovery & 89.79\% & 0.6272 & 0.6748 & 0.8850 & 0.5696 \\
\midrule
\multicolumn{6}{@{}l}{\textbf{\color{black}(b) Matched compact-prompt comparison}} \\
Base & 96.85\% & 0.6192 & 0.6281 & 0.9558 & 0.4506 \\
SAC & 85.12\% & 0.5679 & 0.6456 & 0.8400 & 0.5577 \\
Base + recovery & 97.35\% & 0.6207 & 0.6276 & 0.9608 & 0.4450 \\
SAC + recovery & 88.15\% & 0.5796 & 0.6397 & 0.8693 & 0.5344 \\
\bottomrule
\end{tabular}
\par\vspace{1pt}{\fontsize{7}{8}\selectfont Panel (b) matches Base and SAC in the prompt, observation and candidate budgets, and downstream modules. Across panels, the SAC model weights and initial sampled frames are identical, but proposal instructions and reference counts differ (Appendix~\ref{sec:proposal-prompts}). Vis. non-empty denotes GT-visible non-empty rate.\par}
\end{table}

\paragraph{Support-aware proposal control.} To evaluate SAC, we compare Base and SAC under matched compact prompts, observation budgets, and frozen downstream components (Table~\ref{tab:operating-modes}(b)). SAC increases covered \jfmetric{} from $0.6281$ to $0.6456$, while output coverage decreases from $96.85\%$ to $85.12\%$, all-query accurate-reference rate from $68.10\%$ to $61.03\%$, and full-set \jfmetric{} from $0.6192$ to $0.5679$. The accurate-reference proportion among outputs increases from $70.31\%$ to $71.70\%$. These results reveal a quality-coverage trade-off, with higher average quality among retained outputs but lower full-set performance.

At 30B-A3B, Table~\ref{tab:reliability} reports Base with uniform observations ($0.6669$), whereas Table~\ref{tab:resource-interventions}(b) reports SAC with mixed observations ($0.6594$). We therefore assess SAC through matched comparisons in Table~\ref{tab:app-capacity-profile}(c). Under mixed sampling, SAC changes full-set \jfmetric{} from $0.6569$ to $0.6594$, increases High-$\jmetric$@90 from $31.02\%$ to $33.29\%$, and reduces Low-$\jmetric$@50 from $33.67\%$ to $31.90\%$. Under uniform sampling, Low-$\jmetric$@50 instead increases from $31.53\%$ to $32.41\%$. The Low-$\jmetric$@50 interaction is $-2.65$ percentage points (95\% CI $[-5.03,-0.26]$). These findings suggest that SAC's benefits at 30B-A3B are more selective and observation-dependent, as the stronger Base already provides high reference availability, leaving limited room for additional coverage gains.

\paragraph{Conditional recovery.} Recovery revisits expressions without initial outputs while preserving existing predictions. In the original SAC configuration, recovery improves output coverage from $71.37\%$ to $89.79\%$ and full-set \jfmetric{} from $0.5331$ to $0.6272$, with lower native target-absent recall (Table~\ref{tab:operating-modes}(a)). Under the matched compact protocol, recovery adds accurate references for 12 SAC expressions and 2 Base expressions. The SAC recovery gain in full-set \jfmetric{} exceeds Base by $1.03$ percentage points (95\% CI $[0.42,1.67]$), although SAC retains lower final full-set \jfmetric{} (Appendix~\ref{sec:matched-control-recovery}). Recovery therefore restores useful references for some initially unanswered expressions without eliminating the quality-coverage trade-off.

\Needspace{5\baselineskip}
\subsection{Resource Allocation and Computational Cost}

\paragraph{Candidate budget.} To assess the value of alternative frame-level proposals, we increase the candidate limit from one to three while fixing the 4B model trained for SAC, Direct proposal policy, observations, and SAMTok. The larger budget improves full-set accurate-reference rate and conditional local quality, with little change in proposal coverage, as shown in Table~\ref{tab:candidate-budget}.

\begin{table}[!t]
\centering
\caption{\color{black}A small candidate budget improves reference formation with similar proposal coverage.}
\label{tab:candidate-budget}
\footnotesize
\setlength{\tabcolsep}{5pt}
\begin{tabular}{lrrr}
\toprule
\textbf{Budget} &
\textbf{Prop. cov.} &
\textbf{Acc. ref.} &
\textbf{Local \jfmetric{}} \\
\midrule
$K=1$ & 96.97\% & 59.27\% & 0.5968 \\
$K\leq3$ & 96.22\% & 63.18\% & 0.6276 \\
\bottomrule
\end{tabular}
\par\smallskip{\scriptsize Acc. ref. uses any qualifying candidate, while local \jfmetric{} uses the selected reference.}
\end{table}

\paragraph{Observation count.}\leavevmode{}
Moving from 32 to 64 uniformly sampled frames recovers 21 additional proposals and raises the full-set accurate-reference rate by only $0.38$ points, while conditional local \jfmetric{} falls by $0.0084$, as shown in Table~\ref{tab:resource-interventions}(a). The limited reference-quality gain shows diminishing returns from increasing observation count alone.

\begin{table}[!t]
\centering
\caption{\color{black}Resource allocation and reliability. (a) Observation count. (b) Proposal-model variants under SAC. (c) Reference redundancy. Observation budget, proposal-model choice, and reference allocation have different effects on coverage and mask quality.}
\label{tab:resource-interventions}
\scriptsize

\begin{minipage}[t]{0.265\textwidth}
\vspace{0pt}
\centering
\textbf{\color{black}(a) Observation count}\par\vspace{2pt}
\setlength{\tabcolsep}{1.5pt}
\begin{tabular}{lccc}
\toprule
\textbf{Obs.} & \textbf{\shortstack{Prop.\\cov.}} & \textbf{\shortstack{Acc.\\ref.}} & \textbf{\shortstack{Local\\\jfmetric{}}} \\
\midrule
32 uniform & 84.24\% & 65.95\% & 0.6570 \\
64 uniform & 86.89\% & 66.33\% & 0.6486 \\
\bottomrule
\end{tabular}
\end{minipage}
\hfill
\begin{minipage}[t]{0.49\textwidth}
\vspace{0pt}
\centering
\textbf{\color{black}(b) Proposal-model variants under SAC}\par\vspace{2pt}
\setlength{\tabcolsep}{1.5pt}
\begin{tabular}{lccccc}
\toprule
\textbf{Model} & \textbf{\shortstack{Out.\\cov.}} & \textbf{\shortstack{Acc.\\ref.}} & \textbf{\shortstack{Median\\\jfmetric{}}} & \textbf{\shortstack{Mean\\\jfmetric{}}} & \textbf{\shortstack{Abs.\\rec.}} \\
\midrule
4B & 89.41\% & 65.70\% & 0.7772 & 0.6100 & \textbf{0.5887} \\
8B & 94.07\% & 71.63\% & 0.7659 & 0.6114 & 0.4799 \\
30B-A3B & \textbf{97.35\%} & \textbf{77.18\%} & \textbf{0.7988} & \textbf{0.6594} & 0.5100 \\
\bottomrule
\end{tabular}

\end{minipage}
\hfill
\begin{minipage}[t]{0.225\textwidth}
\vspace{0pt}
\centering
\textbf{\color{black}(c) Reference redundancy}\par\vspace{2pt}
\setlength{\tabcolsep}{1.5pt}
\begin{adjustbox}{max width=\linewidth}
\begin{tabular}{lccc}
\toprule
\textbf{Refs.} & \textbf{\shortstack{Mean\\\jfmetric{}}} & \textbf{W/T/L} & \textbf{\shortstack{Abs.\\rec.}} \\
\midrule
Rank-1 & 0.6667 & -- & 0.5221 \\
Up to 3 & 0.7009 & 286/31/249 & 0.4743 \\
\bottomrule
\end{tabular}
\end{adjustbox}

\end{minipage}
\par\smallskip{\scriptsize Panel (a) uses the frozen 4B proposal model and fixed reference-formation components. All variants in (b) use 32 relevance-guided and 32 uniformly sampled frames without conditional recovery. In (b), Acc. ref. counts any qualifying candidate. In (c), both rows are evaluated on the same 566 SAC-only outputs. W/T/L denotes wins, ties, and losses relative to Rank-1.}
\end{table}

\paragraph{Proposal-model capacity.}\leavevmode{} With the same mixed observation policy and frozen downstream modules, moving from 4B to 8B increases output coverage and accurate-reference rate, while mean \jfmetric{} changes only from $0.6100$ to $0.6114$. The 30B-A3B variant with SAC reaches $0.6594$ (Table~\ref{tab:resource-interventions}(b), Appendix Table~\ref{tab:app-capacity-profile}(a)). These results suggest that stronger proposal models can improve both high-quality successes and the low-quality failure tail, although target-absent recall does not improve consistently.

\paragraph{Reference count.} On the same 566 MeViS outputs, propagating up to three references raises mean final \jfmetric{} from $0.6667$ to $0.7009$, but 249 expressions regress and native target-absent recall falls from $0.5221$ to $0.4743$ (Table~\ref{tab:resource-interventions}(c)). Of these regressions, 204 occur with all references reaching local IoU $\geq0.5$, showing that locally accurate masks do not guarantee consistent multi-reference propagation, as detailed in Appendix Table~\ref{tab:added-reference-audit}. On 1158 matched Dynamic and Hybrid Long-RVOS expressions, additional references lower mean \jfmetric{} from $0.7207$ to $0.7069$ and increase non-empty predictions on GT-empty frames from $0.3361$ to $0.4152$, despite slightly improving $\jmetric$ at the first visible frame after reappearance ($0.4919$ to $0.5038$). These results show that the effect of additional references depends on temporal structure, involving a trade-off between reappearance quality and false-positive propagation.

\paragraph{Computational cost.}\label{sec:computational-cost} At comparable mean accuracy in Table~\ref{tab:reliability}, our framework uses $12.38$ GPU-hours on MeViS \texttt{valid\_u}, versus $40.66$ for Refer-Agent-9B, including a recovery increment. In the SAC-only configuration, target resolution, reference formation, and propagation account for $21.7\%$, $14.2\%$, and $64.0\%$ of aggregate device time. Propagation accounts for the largest share of aggregate device time.

These comparisons show that increasing candidate budgets, observation counts, model capacity, or reference numbers does not yield uniform improvements, highlighting the need to balance inference resources against reference quality, output coverage, and temporal behavior.

\begingroup
\setlength{\parskip}{3pt plus 1pt minus 1pt}
\subsection{Qualitative Comparisons}
Fig.~\ref{fig:qualitative} shows examples in which several baselines segment a similar distractor while our framework retains the referred instance. These cases illustrate target-identity errors that aggregate mask scores do not localize.

\begin{figure}[!t]
\centering
\setlength{\parskip}{0pt}
\setlength{\abovecaptionskip}{3pt}
\includegraphics[width=\textwidth]{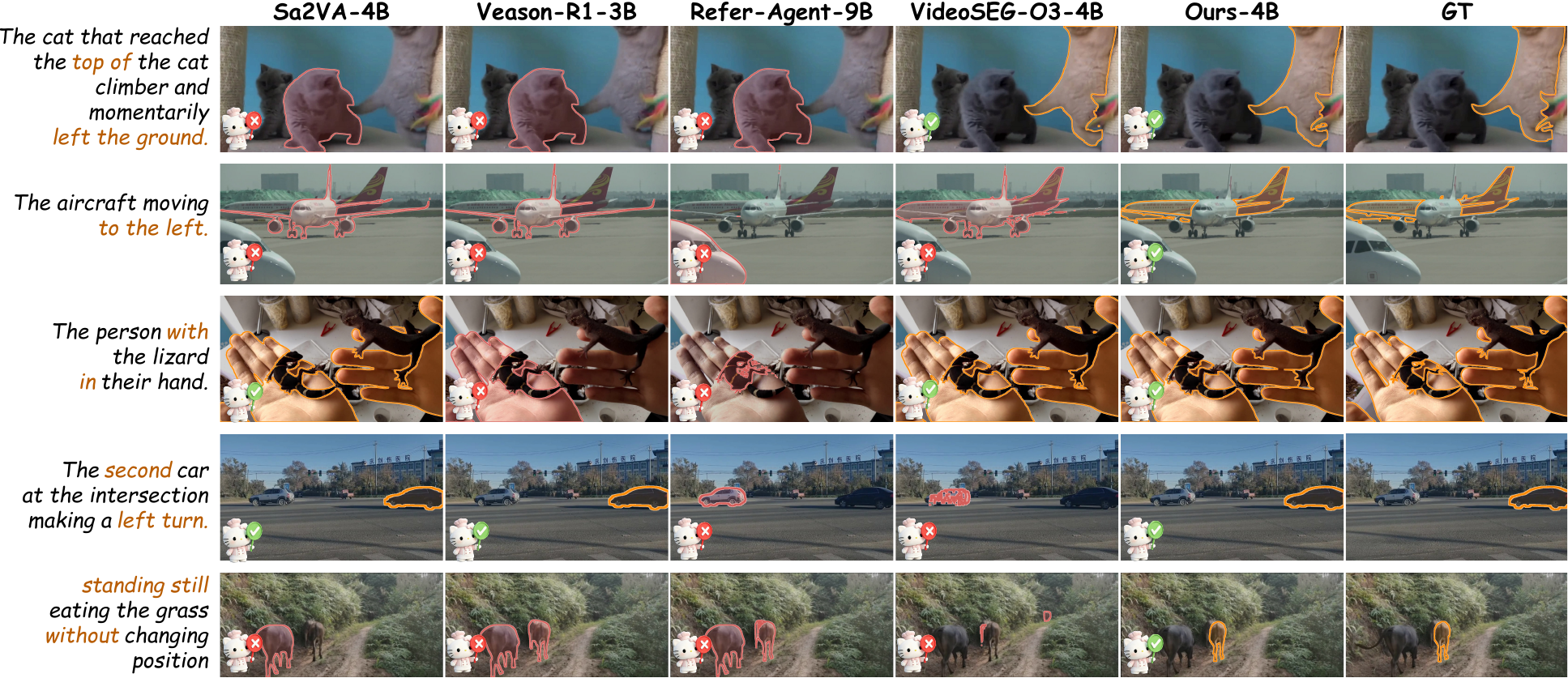}\par
\caption{\color{black}Qualitative comparisons. Ours preserves the referred instance, whereas several baselines switch to a similar distractor.}
\label{fig:qualitative}
\end{figure}

\begin{samepage}
\Needspace{8\baselineskip}
\section{Discussion}
\label{sec:discussion}
\paragraph{\color{black}Frame roles and target preservation.} A key frame can serve two distinct purposes: providing temporal evidence to identify the target or a clear image for mask generation. These roles need not coincide, motivating separate video-level target resolution and single-frame reference formation. Additional references may improve segmentation at target reappearance but also increase false positives during target-absent intervals, reducing overall segmentation quality in long videos.

\par\end{samepage}

\paragraph{\color{black}Model capacity and reliability control.} Increasing proposal-model capacity improves some outcome measures but does not improve them uniformly. In the matched 4B comparison, SAC raises covered \jfmetric{} while reducing output coverage and full-set \jfmetric{}. Conditional recovery increases coverage and full-set \jfmetric{} in Table~\ref{tab:operating-modes}(a), with lower native target-absent recall. At 30B-A3B, SAC changes the quality distribution under different observation policies, even when changes in mean accuracy are small. These results motivate jointly considering model capacity, observation allocation, and proposal decisions.

\section{Conclusion}
We trace RVOS errors from frame-level proposals through reference masks to final video predictions. Manual attribution identifies distinct sources of reference errors, while matched GT-reference intervention quantifies the effect of initialization and reveals residual propagation failures. These findings support a modular framework that connects target resolution, reference formation, and video propagation through frame-local descriptions and reference masks. Evaluating mask quality alongside output coverage and target-absent behavior makes the benefits and costs of proposal control, recovery, and reference allocation explicit. Our framework achieves competitive segmentation accuracy with lower GPU time than the compared agentic baseline.

\paragraph{Limitations.}\leavevmode{}
Our diagnosis uses Qwen3-VL, SAMTok, and SAM3, and its generalization to other component choices remains untested. Manual attribution assigns one primary category to each failure, and GT interventions evaluate reference initialization on fixed selected frames. MeViS \texttt{valid\_u} supports framework development, complemented by evaluation on the disjoint \texttt{valid} split.

\par\endgroup
\clearpage

\subsection*{AI use statement}
AI tools assisted language editing and typesetting checks.

\subsection*{Reproducibility statement}
The main paper reports the controlled interfaces, evaluation measures, and
framework configurations. The appendix documents frozen components, training and
decoding settings, exact proposal prompts, evaluation details, robustness checks, and
computational-cost accounting. 

\begingroup
\interlinepenalty=10000
\bibliography{evidence_to_seed_rvos_refs}
\bibliographystyle{iclr2027_conference}
\endgroup

\clearpage
\setlength{\textfloatsep}{12pt plus 2pt minus 2pt}
\setlength{\floatsep}{8pt plus 2pt minus 2pt}
\setlength{\intextsep}{12pt plus 2pt minus 2pt}
\appendix
\raggedbottom
\section{Qualitative Examples}
\label{sec:qualitative-supplement}
\begin{figure}[!h]
\centering
\includegraphics[width=0.85\textwidth]{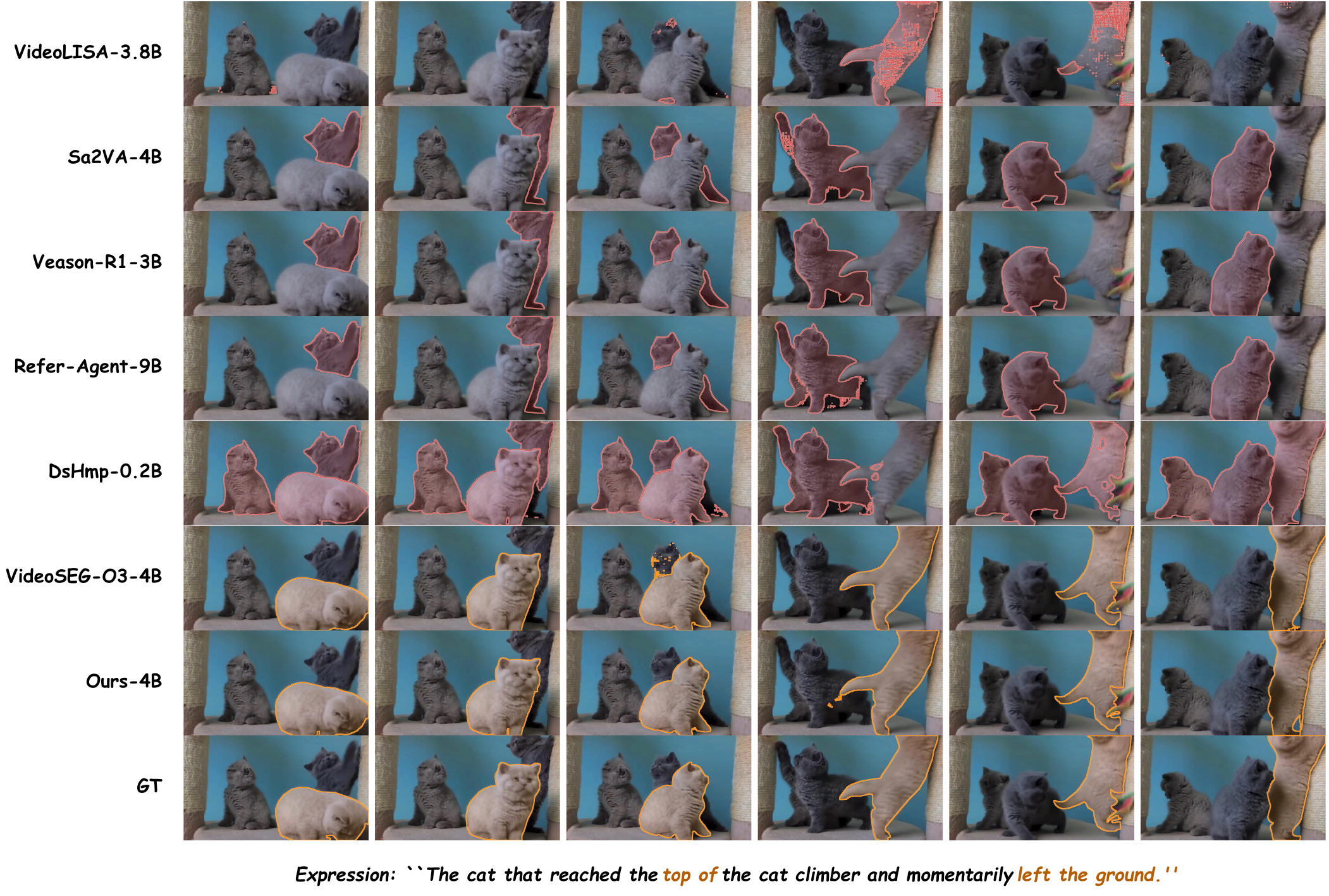}

\vspace{5mm}
\includegraphics[width=0.85\textwidth]{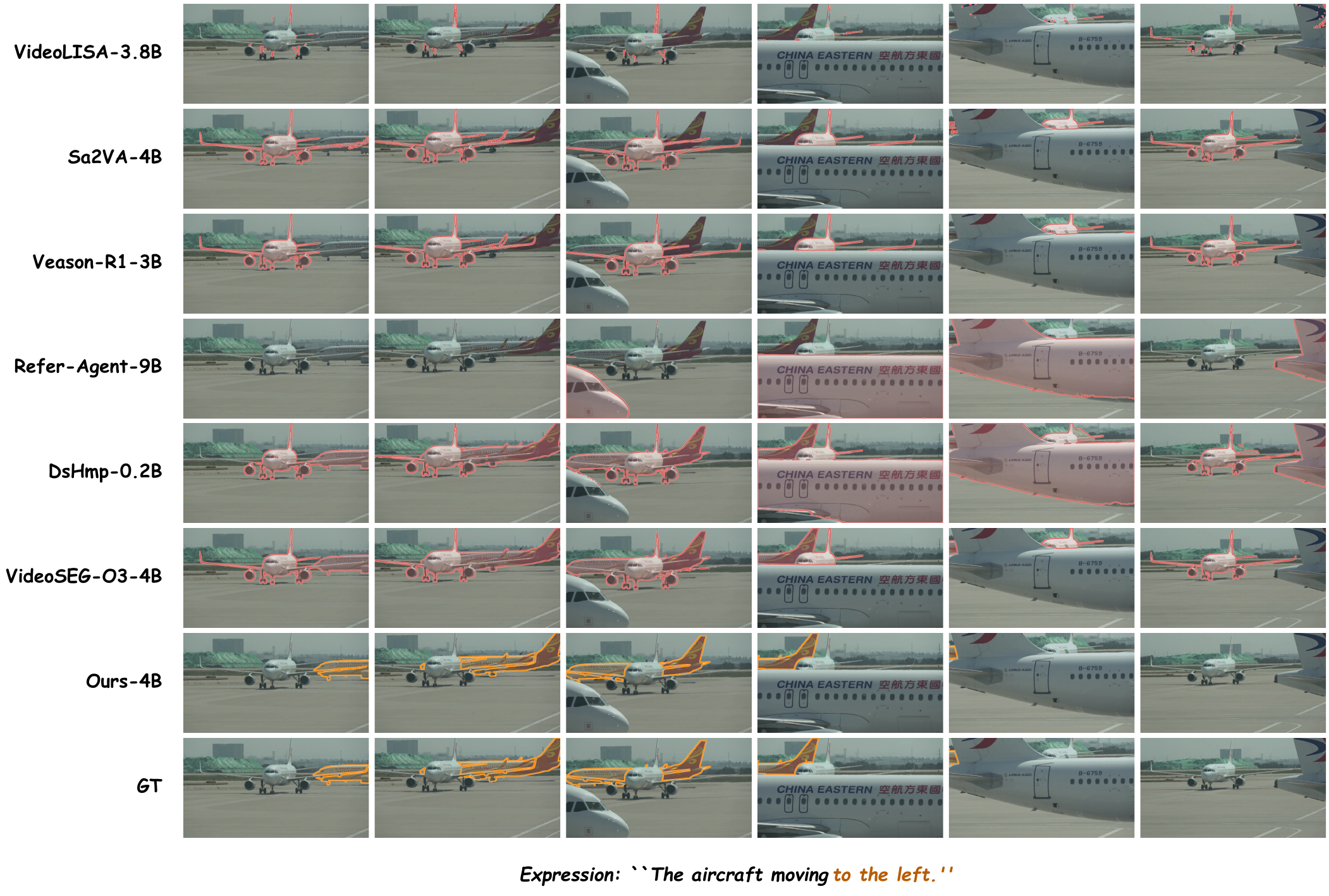}
\caption{\color{black}Additional comparisons on MeViS \texttt{valid\_u}. Within each example, all methods are shown on the same six frames. The selected sequences illustrate \mbox{target identity preservation.}}
\label{fig:app-qualitative-comparison-a}
\end{figure}

\begin{figure}[!t]
\centering
\includegraphics[width=0.85\textwidth]{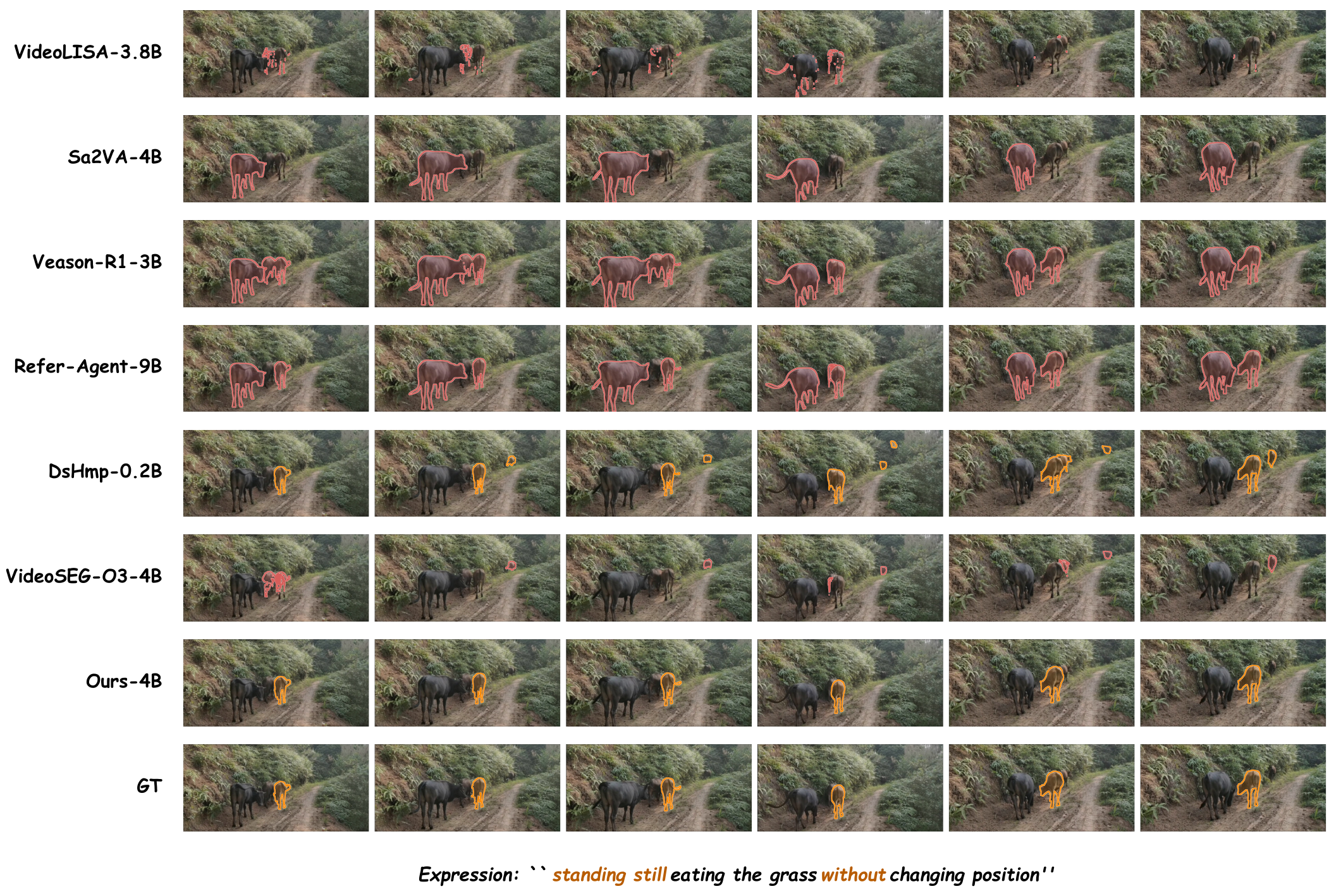}
\caption{\color{black}Additional comparisons on MeViS \texttt{valid\_u}. Within each example, all methods are shown on the same six frames. The selected sequences illustrate \mbox{target identity preservation.}}
\label{fig:app-qualitative-comparison-c}
\end{figure}

\begin{figure}[!t]
\centering
\includegraphics[width=0.99\textwidth]{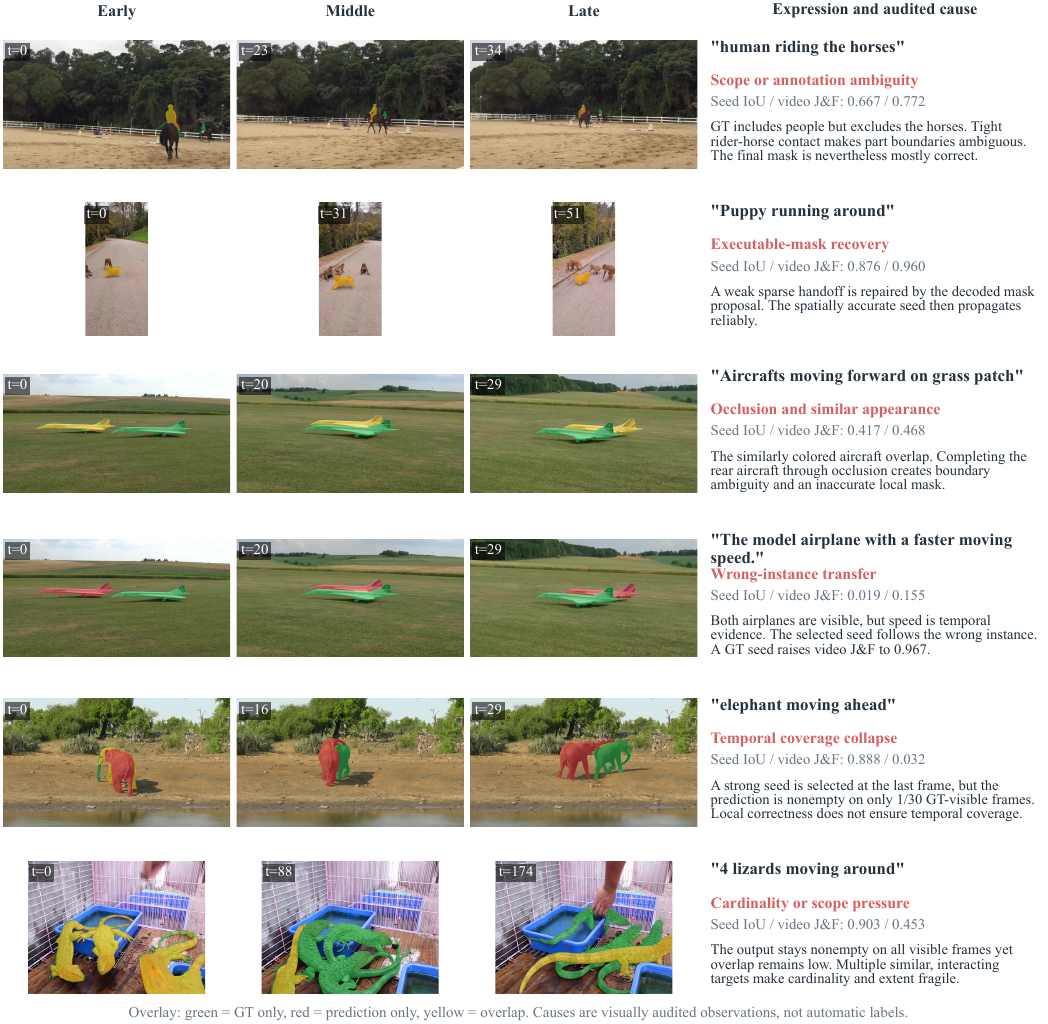}
\caption{\color{black}Audited reference-mask-to-video outcomes. Each row shows early, middle, and late frames with GT-only regions in green, prediction-only regions in red, and overlap in yellow. Cases show ambiguous target extent or annotations, successful propagation from an accurate reference, occlusion, propagation of an incorrect instance, missing masks over time, and errors in the number of target instances. Seed IoU denotes reference-mask IoU. The labels summarize manual inspection of the predicted masks.}
\label{fig:app-qualitative}
\end{figure}

\suppressfloats[t]
Figs.~\ref{fig:app-qualitative-comparison-a}--\ref{fig:app-qualitative-comparison-c} show selected MeViS comparisons. Fig.~\ref{fig:app-qualitative} illustrates successful and failed reference-to-video outcomes, including identity, scope, occlusion, and temporal-coverage errors. These examples show the mask errors summarized by the main-paper metrics.

\clearpage
\begingroup
\makeatletter
\setlength{\@fptop}{0pt plus 1fil}
\setlength{\@fpbot}{0pt plus 1fil}
\makeatother
\begin{figure}[p]
\centering
\includegraphics[width=0.85\textwidth]{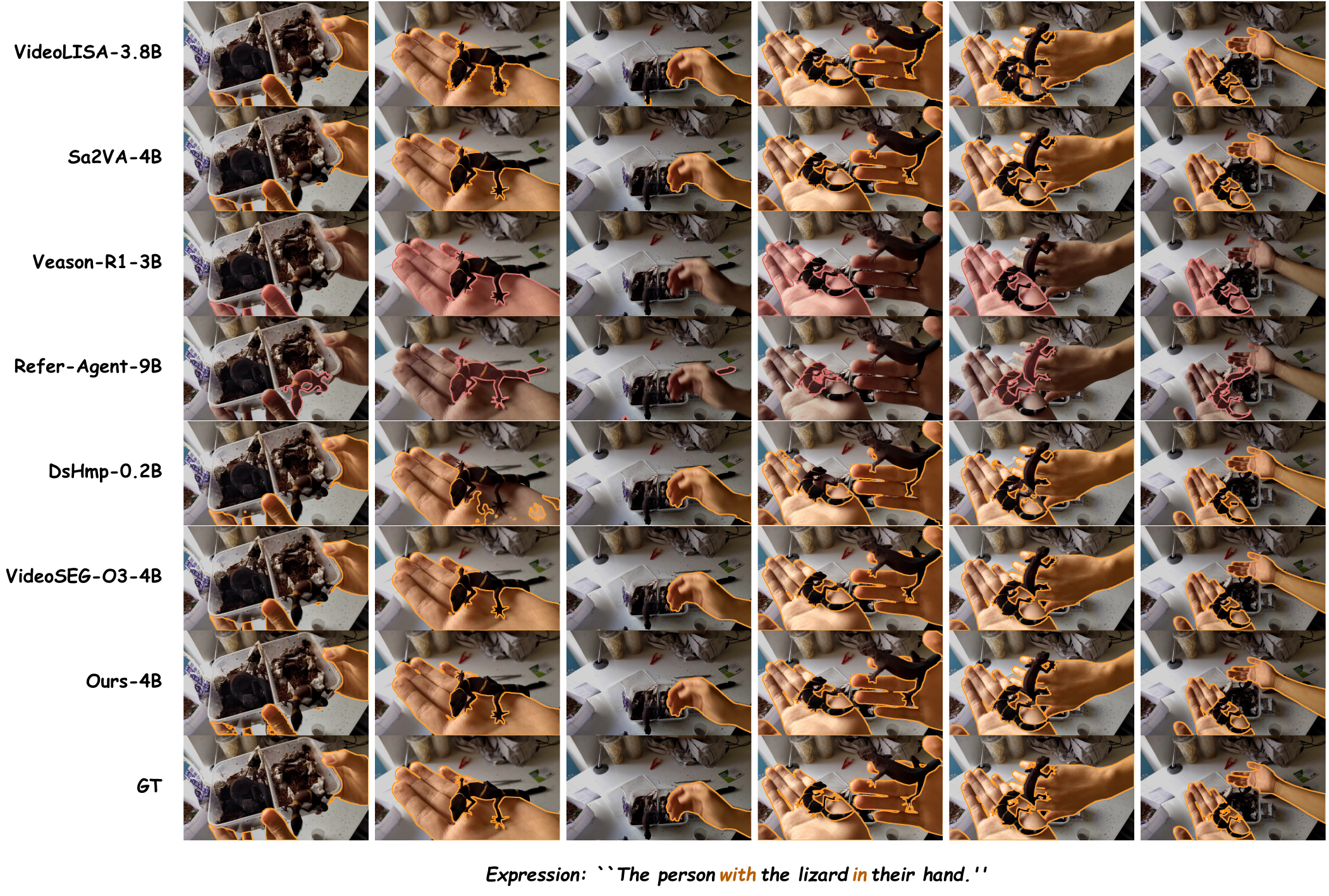}

\vspace{5mm}
\includegraphics[width=0.85\textwidth]{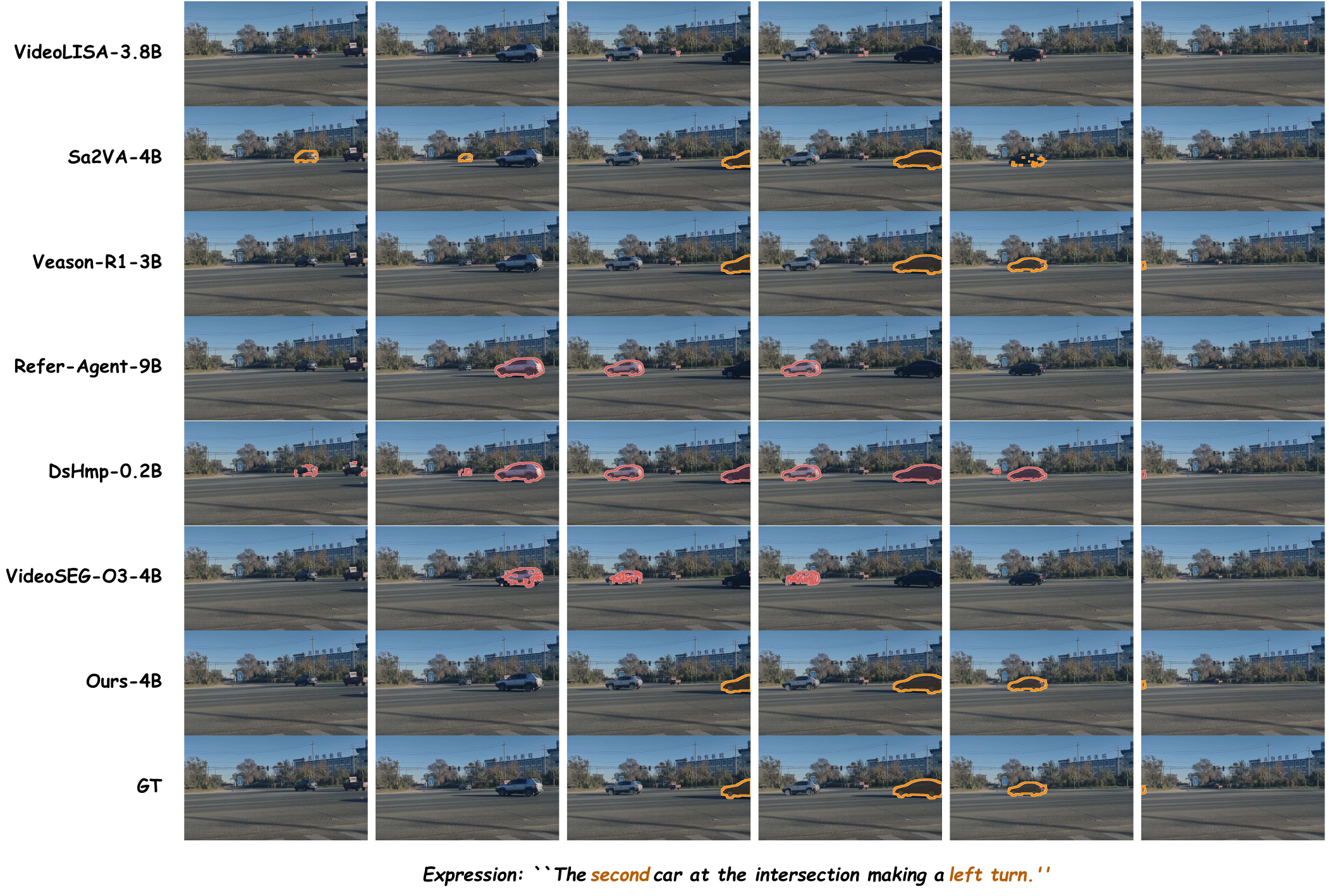}
\caption{\color{black}Additional comparisons on MeViS \texttt{valid\_u}. Within each example, all methods are shown on the same six frames. The selected sequences illustrate \mbox{target identity preservation.}}
\label{fig:app-qualitative-comparison-b}
\end{figure}
\clearpage
\endgroup

\clearpage

\section{Implementation and Evaluation Details}

\subsection{Components, Inference, and Evaluation}\label{sec:inference-details}
Our framework uses Qwen3-VL-4B-Instruct, frozen SAMTok-4B, and frozen SAM3. Candidate rank is preserved, and duplicate frame indices are removed before propagation. SAMTok processes selected frames independently. SAM3 receives reference masks in candidate-rank order as separate object tracks associated with the same expression in a shared inference state and unions their predictions within each frame. Forward propagation starts at the earliest reference frame, followed by reverse propagation from the latest. The reverse prediction is retained where both directions overlap, and each reference mask is restored at its reference frame. Recovery retains accepted first-pass predictions and keeps outputs from separate passes separate.

Relevance-guided sampling uses Qwen3-VL-Embedding \citep{Li_2026_Qwen3VLEmbedding} to encode the expression, video clips, and a video overview as embeddings $e$, $c_i$, and $v$:
\begin{equation}
r_i=e^\top(c_i-v),\qquad
\tilde r_i=\begin{cases}r_i,&r_i\geq0,\\-\infty,&r_i<0.\end{cases}
\end{equation}
A softmax over finite scores defines the sampling distribution. The recovery pass combines 32 relevance-guided and 32 uniformly sampled frames, removes duplicate indices, and restores temporal order.

All comparisons on MeViS \texttt{valid\_u} use the same 793 expressions and evaluator. Conversion scripts change only prediction formats. Missing outputs receive empty masks, and native target-absent recall is averaged over expressions containing GT-empty frames. High-$\jmetric$@$\tau$ and Low-$\jmetric$@$\tau$ count expressions with video $\jmetric$ at least and below $\tau$, respectively. Native target-absent recall averages each eligible expression's fraction of GT-empty frames assigned empty predictions. GT-visible non-empty rate similarly averages each expression's fraction of visible frames receiving non-empty predictions, with mask correctness evaluated by \jfmetric{}. The original 4B-to-8B intervals resample expressions independently. GT-reference intervention and matched 4B control intervals resample whole videos, preserving dependence among their expressions. The Ours-to-Refer-Agent comparison uses 20,000 paired bootstrap resamples of the same 50 videos, with expression-weighted pooled means and seed 20261109. The Low-$\jmetric$@30 difference is $-1.26$ percentage points, with 95\% CI $[-5.70,3.69]$.

\subsection{SAC Adaptation}
The 20,000 adaptation examples comprise 8,930 from MeViS and 11,070 from Long-RVOS. The 2:1:1 mixture contains 10,000 cases with the target visible in both the sampled observations and a designated frame, 5,000 with the target visible elsewhere in the sampled observations but absent from the designated frame, and 5,000 where the target is not visible in any sampled observation. The designated frame is included in the sampled input. Each example uses up to 32 frames. Short videos may supply \mbox{fewer distinct frames.}

For SAC, we train rank-32 adapters \citep{Hu_2022_ICLR_LoRA} with alpha 64, dropout 0.05, one epoch, learning rate $7\times10^{-6}$, and effective batch size 64. The vision tower, SAMTok, and SAM3 remain frozen. Training targets specify visibility in the sampled observations and designated frame. They retain the referring expression as target text when the designated frame contains the target and omit the description otherwise. Mask overlap and final video \jfmetric{} are not directly optimized. No validation or test example or mask is used for optimization.

\subsection{Proposal Policies}
\label{sec:proposal-prompts}
Table~\ref{tab:app-prompts} summarizes the three policies. Appendix~\ref{sec:exact-prompts} reproduces their complete text. Each receives the expression, candidate limit, and a mapping from sampled observations to original frame indices.

\begin{table}[!t]
\centering
\caption{\color{black}Controlled target-proposal policies. Candidate limits specify the maximum \mbox{number of frame-level proposals.}}
\label{tab:app-prompts}
\small
\begin{tabular}{p{0.20\textwidth}p{0.71\textwidth}}
\toprule
\textbf{Policy} & \textbf{Required decision} \\
\midrule
Direct & Return up to three easy-to-segment candidate frames and local descriptions. Return none if no plausible target is visible. \\
Presence-checked & Decide whether observations visibly support the referred target before returning up to three candidates. Return no candidates when category resemblance is \mbox{the only support.} \\
Evidence-first & Resolve target scope and distinguishing temporal relations, summarize supporting observations, and cover distinct visibility periods \mbox{before returning candidates.} \\
\bottomrule
\end{tabular}
\end{table}

Direct returns frame-level proposals, presence-checked requests an explicit support decision, and evidence-first adds explicit evidence reasoning. In Table~\ref{tab:operating-modes}(b), Base and SAC use the same presence-checked prompt and differ in whether the proposal model has been trained for SAC. The comparison in Table~\ref{tab:proposal-representation} fixes components, observations, and candidate budget while changing the complete proposal policy.

The SAC results in Table~\ref{tab:operating-modes}(a) and (b) use the same model weights, identical initial sampled-frame indices, and a 262,144-pixel budget per frame. In (a), the initial prompt requests candidates, local descriptions, boxes, and positive/negative points. Recovery uses revised instructions. In (b), both passes use the presence-checked prompt in Appendix~\ref{sec:prompt-presence}, which requests candidates and local descriptions without boxes or points. Both panels use SAMTok reference masks for propagation. Before recovery, the counts of SAC outputs using one, two, and three references are (16, 1, 549) in (a) and (607, 3, 65) in (b), respectively.

The Section~\ref{sec:diagnosis} diagnostic uses the 4B model trained for SAC with the Direct proposal policy (Appendix~\ref{sec:prompt-direct}) and 32 relevance-guided plus 32 uniformly sampled frames, with duplicate indices removed. Table~\ref{tab:resource-interventions}(a) uses Base with a prompt requesting evidence and candidate status, local descriptions, and suggestions for further observations, with a 313,600-pixel budget per frame. Its settings with 32 and 64 uniformly sampled frames share this prompt and pixel budget.

\subsection{Dataset Characteristics and Output Coverage}
\label{sec:dataset-characteristics}

\begin{table}[!t]
\centering\footnotesize
\caption{Annotation statistics for the benchmark splits evaluated in Table~\ref{tab:capabilities}.}
\label{tab:dataset-characteristics}
\setlength{\tabcolsep}{2.5pt}
\begin{tabular}{@{}l r r rr rr r rr@{}}
\toprule
\multirow{2}{*}{\textbf{Dataset / split}} & \multirow{2}{*}{\textbf{Videos}} & \multirow{2}{*}{\textbf{Expressions}} & \multicolumn{2}{c}{\textbf{Frames}} & \multicolumn{2}{c}{\textbf{Words}} & \multirow{2}{*}{\shortstack{\textbf{GT-empty}\\\textbf{(\%)}}} & \multicolumn{2}{c}{\textbf{Small targets (\%)}} \\
\cmidrule(lr){4-5}\cmidrule(lr){6-7}\cmidrule(l){9-10}
 & & & Mean & Median & Mean & Median & & $<1\%$ & $<5\%$ \\
\midrule
MeViS \texttt{valid\_u} & 50 & 793 & 68.8 & 54.5 & 7.7 & 7.0 & 6.46 & 14.94 & 53.85 \\
MeViSv2 \texttt{valid\_u} & 50 & 907 & 68.8 & 54.5 & 7.6 & 7.0 & 10.17 & 14.89 & 52.77 \\
ReVOS \texttt{valid} & 416 & 5,822 & 30.5 & 20.5 & 9.6 & 9.0 & 12.25 & 21.44 & 54.69 \\
ReasonVOS \texttt{valid} & 91 & 458 & 104.5 & 90.0 & 14.1 & 13.0 & 14.80 & 41.43 & 75.20 \\
Long-RVOS test & 226 & 2,641 & 381.0 & 376.5 & 14.3 & 13.0 & 29.89 & 17.34 & 44.87 \\
\bottomrule
\end{tabular}
\par\vspace{2pt}{\scriptsize Frames: annotated frames per unique video. Words: whitespace-separated words per expression. GT-empty percentages use all expression-frame pairs. Small-target percentages use GT-visible pairs with GT-mask area below 1\% or 5\% of the image. Multi-instance expressions use the union of their GT masks.\par}
\end{table}

\paragraph{Dataset characteristics.}
As shown in Table~\ref{tab:dataset-characteristics}, Long-RVOS test combines long annotated sequences with frequent target absence, whereas ReasonVOS has the highest small-target proportion. These characteristics place different demands on temporal identity preservation, the proposal model's fine-grained target discrimination, and reference-mask generation.

\paragraph{Relation to output behavior.}
Small targets and intermittent visibility can limit the evidence available in sampled observations. Native absent recall also includes empty predictions assigned to expressions without outputs, so it is interpreted jointly with coverage and full-set \jfmetric{} (Table~\ref{tab:capabilities}). These comparisons describe the observed operating points without isolating the effects of individual dataset characteristics.

\begin{table}[!t]
\centering\footnotesize
\caption{Matched GT-reference intervention on the same selected frames. Failure means final $\jfmetric<0.5$. All means are expression-weighted.}
\label{tab:expanded-gt}
\setlength{\tabcolsep}{5pt}
\begin{tabular}{@{}lrrrrrr@{}}
\toprule
\textbf{Predicted reference} & \textbf{$N$} & \textbf{Pred. \jfmetric{}} & \textbf{GT \jfmetric{}} & \textbf{$\Delta$\jfmetric{}} & \textbf{Pred. fails} & \textbf{GT fails} \\
\midrule
Accurate & 501 & 0.8414 & 0.8789 & +0.0375 & 20 & 9 \\
Inaccurate & 237 & 0.1562 & 0.8792 & +0.7230 & 216 & 10 \\
All GT-visible & 738 & 0.6214 & 0.8790 & +0.2576 & 236 & 19 \\
\bottomrule
\end{tabular}
\end{table}

\section{Supplementary Evaluation Results}

\subsection{Reference Diagnostics}
\begingroup
\label{sec:gt-intervention-expanded}
The expanded intervention matches all 738 expressions whose selected frames contain the target, using video ID, expression ID, and selected-frame index. It replaces the selected predicted mask with the GT mask and keeps the propagation configuration fixed. Table~\ref{tab:expanded-gt} includes the 237 cases with inaccurate predicted references. The remaining 55 expressions comprise 30 without proposals and 25 with GT-empty selected frames.

The intervention recovers 218 of the 236 below-threshold predictions. Eighteen remain below threshold, and one previously above-threshold prediction regresses. The failure rate decreases from $31.98\%$ to $2.57\%$. For the mean paired difference, we resample all 50 videos with replacement 20,000 times, retain every expression within each sampled video, and recompute the expression-weighted mean. The percentile 95\% interval is $[0.2104,0.3079]$, with random seed 20261107.

\paragraph{Failure attribution protocol.}
The audit assigns one primary label to each of 237 expressions from 42 videos whose selected frame contains the GT target but whose reference IoU is below $0.5$. The counts are 108 target-interpretation errors, 47 incorrect or insufficient local descriptions, 30 unsuitable reference frames, 39 mask-generation failures, and 13 GT errors or expression ambiguities. Local-description errors include missing distinctions between similar instances. Unsuitable frames include targets too small to segment. Eight of the 13 annotation or expression flags note suspected GT errors. Evaluation retains the official annotations.
\endgroup

\paragraph{Threshold sensitivity.}
Table~\ref{tab:app-thresholds} varies the local-IoU and final-\jfmetric{} thresholds in the single-reference analysis. At local IoU $0.5$, selected-reference and any-candidate qualifying sets both contain 501 of 793 expressions. Tables~\ref{tab:proposal-representation} and~\ref{tab:candidate-budget} use the any-candidate rate, while Fig.~\ref{fig:diagnostics} follows the selected reference. Final counts in each row condition on passing that row's local threshold.

\begin{table}[!t]
\centering
\caption{\color{black}Threshold sensitivity of reference qualification and final-video success. Final counts condition on passing the local-IoU threshold in that row. Ref. loss counts expressions below that threshold among the 763 with proposals.}
\label{tab:app-thresholds}
\small
\begin{tabular}{rrrrrrrr}
\toprule
\textbf{\shortstack{Local\\IoU}} & \textbf{\shortstack{Qualified\\$N$}} & \textbf{\shortstack{Ref.\\loss}} & \textbf{\shortstack{Final\\$\geq0.3$}} & \textbf{\shortstack{Final\\$\geq0.4$}} & \textbf{\shortstack{Final\\$\geq0.5$}} & \textbf{\shortstack{Final\\$\geq0.6$}} & \textbf{\shortstack{Final\\$\geq0.7$}} \\
\midrule
$0.3$ & 536 & 227 & 529 & 520 & 502 & 450 & 419 \\
$0.4$ & 525 & 238 & 520 & 511 & 498 & 450 & 419 \\
$0.5$ & 501 & 262 & 497 & 489 & 481 & 444 & 417 \\
$0.6$ & 472 & 291 & 471 & 463 & 457 & 428 & 406 \\
$0.7$ & 424 & 339 & 423 & 420 & 415 & 386 & 368 \\
\bottomrule
\end{tabular}
\end{table}

\subsection{SAC State Migration}
\label{sec:support-control}
Table~\ref{tab:app-adaptation-migration} reports SAC state migration under the verbose-output, evidence-first policy. Qualified means that any decoded candidate reaches local IoU $0.5$. Failed means that candidates are produced but none qualifies. No candidate means that no candidate is produced. Over all 793 expressions, SAC recovers 49 Base failures while moving 43 qualified cases to failure and 27 to No candidate. The higher mean quality on proposed expressions thus reflects both corrected predictions and changes in which expressions receive proposals. Among 57 expressions without candidates under SAC but with candidates under Base, Base proposals have mean local IoU $0.4153$ and a qualifying rate of $47.37\%$. The 693 expressions with candidates under SAC have mean local IoU $0.5716$ and a qualifying rate of $64.94\%$.

\begin{table}[!t]
\centering
\caption{\color{black}Base-to-SAC state migration in the verbose-output control over all 793 expressions. Rows are Base states and columns are SAC states.}
\label{tab:app-adaptation-migration}
\small
\begin{tabular}{lrrr}
\toprule
& \textbf{Qualified} & \textbf{Failed} & \textbf{No candidate} \\
\midrule
Qualified & 401 & 43 & 27 \\
Failed & 49 & 195 & 30 \\
No candidate & 0 & 5 & 43 \\
\bottomrule
\end{tabular}
\end{table}

\subsection{Matched Proposal Control and Recovery}
\label{sec:matched-control-recovery}
\begingroup
The four settings in Table~\ref{tab:operating-modes}(b) use the same 793 expressions from 50 videos, with a compact presence-checked prompt, 32 uniformly sampled frames in the initial pass, and conditional recovery using 32 relevance-guided and 32 uniformly sampled frames. Recovery changes full-set \jfmetric{} by $0.0015$ for Base (95\% CI $[-0.0005,0.0044]$) and $0.0118$ for SAC ($[0.0053,0.0182]$). SAC changes full-set \jfmetric{} by $-0.0513$ without recovery ($[-0.0775,-0.0265]$) and $-0.0411$ with recovery ($[-0.0671,-0.0171]$). Intervals use 10,000 paired video-cluster resamples with random seed 20261108.

Over all 793 expressions, Base, SAC, Base + recovery, and SAC + recovery produce at least one accurate reference for 540 ($68.10\%$), 484 ($61.03\%$), 542 ($68.35\%$), and 496 ($62.55\%$) expressions, respectively. Among expressions receiving outputs, the corresponding proportions are $70.31\%$, $71.70\%$, $70.21\%$, and $70.96\%$.

The recovery gain is $1.03$ percentage points larger for SAC than for Base (95\% CI $[0.42,1.67]$), using the same video resamples for all four settings. Proposal control and recovery can therefore be designed jointly around the desired coverage-quality operating point. For Base, Base + recovery, SAC, and SAC + recovery, expressions without outputs contribute $0.0894/0.0782/0.2067/0.1676$ to native absent recall, respectively, over the same 179 expressions with GT-empty frames. Recall within each setting's output subset is $0.3967/0.3979/0.4425/0.4407$, on $163/165/142/149$ expressions. These contributions distinguish empty predictions due to missing outputs from absent-frame predictions within produced outputs.

\begin{table}[!t]
\centering\footnotesize
\caption{Recovery quality and native target-absent recall decomposition for the configurations in Table~\ref{tab:operating-modes}(a). Empty-frame false-positive rate (FPR) is one minus native target-absent recall over expressions containing GT-empty frames.}
\label{tab:recovery-audit}
\begin{minipage}[t]{.49\linewidth}
\centering
\textbf{\color{black}(a) Native recall}\par\vspace{3pt}
\setlength{\tabcolsep}{3pt}
\begin{tabular}{@{}lrr@{}}
\toprule
\textbf{Quantity} & \textbf{SAC-only} & \textbf{SAC + recovery} \\
\midrule
No output (all) & 227 & 81 \\
\begin{tabular}[c]{@{}l@{}}Expressions with\\GT-empty frames\end{tabular} & 179 & 179 \\
No output in this set & 75 & 36 \\
\begin{tabular}[c]{@{}l@{}}Contribution from\\missing outputs\end{tabular} & 0.4190 & 0.2011 \\
\begin{tabular}[c]{@{}l@{}}Contribution from\\outputs\end{tabular} & 0.2756 & 0.3685 \\
Total absent recall & 0.6946 & 0.5696 \\
Output-only abs. rec. & 0.4743 & 0.4612 \\
Visible non-empty & 0.7055 & 0.8850 \\
\bottomrule
\end{tabular}
\end{minipage}\hfill
\begin{minipage}[t]{.49\linewidth}
\centering
\textbf{\color{black}(b) Recovery outputs}\par\vspace{3pt}
\setlength{\tabcolsep}{3pt}
\begin{tabular}{@{}lrrrr@{}}
\toprule
\textbf{Policy} & \textbf{$N$} & \textbf{\jfmetric{}} & \textbf{$\geq.5$} & \textbf{Empty FPR} \\
\midrule
Recovery & 146 & 0.5737 & 88 & 0.5738 \\
Forced, paired & 146 & 0.4816 & 71 & 0.5423 \\
Forced, all & 227 & 0.5364 & 123 & 0.3967 \\
\bottomrule
\end{tabular}
\par\vspace{3pt}{\scriptsize Forced proposals use the initial observations. The paired rows use the same 146 recovery-output expressions. FPR uses 39 expressions with GT-empty frames in the paired rows and 75 in the ``Forced, all'' row.}
\end{minipage}
\end{table}

\paragraph{Conditional recovery.}\label{sec:recovery-decomposition}
The initial SAC pass leaves 227 expressions without outputs, comprising 219 valid empty candidate responses and eight parsing failures. Recovery produces outputs for 146 of these expressions ($64.32\%$), leaving 81 without outputs while preserving the original 566 predictions. The paired mean gain on the 146 recovery-pass outputs is $0.5111$, from $0.0626$ to $0.5737$. There are 130 improvements, 14 regressions, and two ties. Empty predictions can already receive positive scores on GT-empty frames, so final-output quality and net recovery gain have different meanings. Among the 146 recovered expressions, 88 reach final $\jfmetric\geq0.5$ and 58 remain below it. The 39 recovered expressions with target-absent frames have native absent recall $0.4262$, compared with $1.0$ for their initially empty predictions. Table~\ref{tab:recovery-audit} reports recovery outcomes and the forced-proposal comparisons.

\begin{table}[!t]
\centering
\caption{\color{black}Higher reference-mask IoU is associated with higher final video quality in the 763-expression single-reference analysis, although some propagation failures remain.}
\label{tab:app-conversion}
\small
\begin{tabular}{lrrr}
\toprule
\textbf{Selected local IoU} & \textbf{$N$} & \textbf{Mean final \jfmetric{}} & \textbf{Failure rate} \\
\midrule
$[0,0.3)$ & 227 & 0.0865 & 100.00\% \\
$[0.3,0.5)$ & 35 & 0.5188 & 40.00\% \\
$[0.5,0.7)$ & 77 & 0.6792 & 14.29\% \\
$[0.7,0.9)$ & 236 & 0.8386 & 1.69\% \\
$[0.9,1]$ & 188 & 0.9115 & 2.66\% \\
\bottomrule
\end{tabular}
\end{table}

\paragraph{Recovery observation audit.}
All 146 expressions receiving recovery outputs already have GT-visible frames in their initial observations. Recovery adds distinct observations for 125 expressions, while 21 receive no new frames. The added observations comprise 1706 expression-frame pairs, of which 1560 contain the GT target. Defining a visibility episode as a maximal consecutive run of GT-visible frames in the evaluated sequence, the initial observations cover 167 of 168 episodes across these expressions, and recovery observations cover all 168. Only one previously unseen visibility episode is added.

All 793 expressions contain GT-visible frames, and 179 also contain GT-empty frames. For native target-absent recall, let $\mathcal E$ contain the expressions with GT-empty frames, let $n=|\mathcal E|$, and let $w$ count the expressions in $\mathcal E$ without outputs. Because these expressions receive empty predictions on every frame, their contribution to native target-absent recall is $w/n$. Table~\ref{tab:recovery-audit}(a) reports this contribution separately from that of expressions with outputs.

\endgroup

\subsection{Reference Quality and Paired Redundancy}
\label{sec:reference-redundancy}
Table~\ref{tab:app-conversion} gives the selected-reference quality bins behind Fig.~\ref{fig:diagnostics}(b). The failure rate is the fraction with final video \jfmetric{} below $0.5$ within each bin. Higher reference IoU is associated with higher final video \jfmetric{}, although some accurate references still lead to failed video predictions.

\label{sec:operating-modes-deployed}

The redundancy comparison uses the same 566 SAC-only outputs. Increasing propagated references from one to three changes mean final \jfmetric{} from $0.6667$ to $0.7009$, with 286 wins, 31 ties, and 249 losses. On this paired covered set, native target-absent recall changes from $0.5221$ to $0.4743$. The full-set SAC-only recall of $0.6946$ also includes empty predictions assigned to expressions without outputs and therefore uses a different denominator from the paired comparison.

\begingroup
\paragraph{Added-reference quality.}\label{sec:added-reference-audit}
Table~\ref{tab:added-reference-audit} partitions the 566 paired outputs into accurate additions, at least one inaccurate addition, and no additional reference. Groups use the actual propagated references after same-frame deduplication. Accurate additions require every added mask to reach local IoU $0.5$. The separate all-accurate subset also requires Rank-1 to meet this threshold. Of the 249 regressions, 41 contain an inaccurate addition, 204 have all references accurate, and four have an inaccurate Rank-1 mask with accurate additions.

\begin{table}[!t]
\setlength{\parskip}{0pt}
\centering\footnotesize
\caption{Paired reference redundancy, grouped by added-reference quality. W/T/L denotes improved, tied, and degraded expressions. W/T/L and $\Delta$ are relative to Rank-1.}
\label{tab:added-reference-audit}
\begin{minipage}[t]{0.60\linewidth}
\vspace{0pt}\centering
\textbf{\color{black}(a) Added-reference quality}\par\vspace{2pt}
\setlength{\tabcolsep}{2.5pt}
\begin{tabular}{@{}lrr@{/}r@{/}rrr@{}}
\toprule
\textbf{Added references} & \textbf{$N$} & \multicolumn{3}{c}{\textbf{W/T/L}} & \textbf{$\Delta$\jfmetric{}} & \textbf{Abs. rec.} \\
\midrule
Accurate additions & 382 & 174 & 0 & 208 & +0.0357 & 0.8298 \\
Inaccurate additions & 168 & 112 & 15 & 41 & +0.0337 & 0.0584 \\
No addition & 16 & 0 & 16 & 0 & 0.0000 & 0.5074 \\
\midrule
All paired outputs & 566 & 286 & 31 & 249 & +0.0341 & 0.4743 \\
\midrule
All refs. accurate & 376 & 161 & 11 & 204 & +0.0233 & 0.8789 \\
\bottomrule
\end{tabular}
\end{minipage}\hfill
\begin{minipage}[t]{0.37\linewidth}
\vspace{0pt}\centering
\textbf{\color{black}(b) Stricter thresholds}\par\vspace{2pt}
\setlength{\tabcolsep}{2.5pt}
\begin{tabular}{@{}lrrr@{}}
\toprule
\textbf{Min. IoU} & \textbf{$N$} & \textbf{W/T/L} & \textbf{$\Delta$\jfmetric{}} \\
\midrule
$0.5$ & 365 & 161/0/204 & +0.0240 \\
$0.7$ & 289 & 124/0/165 & +0.0200 \\
$0.9$ & 108 & 51/0/57 & +0.0134 \\
\bottomrule
\end{tabular}
\end{minipage}
\par\vspace{2pt}{\scriptsize\raggedright Abs. rec. conditions on expressions with GT-empty frames. Their counts are 52, 45, 7, 104, and 52 for the five rows, respectively. Panel (b) includes expressions with at least two propagated references, all meeting the stated local-IoU threshold.\par}
\end{table}

The mean paired gain is $0.0341$, with a video-clustered 95\% interval of $[0.0160,0.0556]$ using the 20,000-draw video-clustered procedure in Appendix~\ref{sec:gt-intervention-expanded}. Across the 249 regressions, mean change is $-0.0424$. Among the 46 with target-absent frames, native absent recall falls from $0.8781$ to $0.7322$.

\endgroup

\begingroup
\paragraph{Temporal visibility groups.}
On MeViS, the mean multi-reference gain is $0.0398$ for 462 always-visible expressions, $0.0101$ for 33 expressions with one visible interval and absence at either end, and $0.0083$ for 71 expressions with reappearance. Native target-absent recall changes by $-0.1515$ in the single-interval group and $+0.0005$ in the reappearance group. These groups use the same 566 paired outputs.

\Needspace{11\baselineskip}
\paragraph{Long-video reference redundancy.}
The Long-RVOS comparison fixes candidate frames and downstream components on 1158 Dynamic and Hybrid expressions. Increasing from one to at most three references gives 350 improvements, 16 ties, and 792 regressions, changing mean \jfmetric{} from $0.7207$ to $0.7069$. Across 119,668 GT-empty frames, the fraction receiving a nonempty prediction rises from $0.3361$ to $0.4152$. Across 2693 reappearance events, mean $\jmetric$ on the first visible frame increases from $0.4919$ to $0.5038$. The main-table Long-RVOS results use the single-reference configuration. These results motivate allocating references by their temporal coverage and propagation behavior, alongside local mask quality.

\subsection{Spatial Reference Interface}
\label{sec:spatial-interface}
The spatial-interface comparison uses the same 566 expressions, candidate frames, and frozen SAM3. One setting initializes SAM3 with candidate-local boxes and positive and negative points. The other uses the selected SAMTok mask. Their mean final \jfmetric{} values are $0.5130$ and $0.6667$, respectively, and native target-absent recall is $0.1944$ and $0.5221$. Each setting produces outputs for the same expressions. The comparison evaluates how spatial initialization affects subsequent propagation.
\endgroup

\begingroup
\setlength{\parskip}{2pt}
\setlength{\intextsep}{3pt}
\setlength{\textfloatsep}{7pt}
\section{Supplementary Model and Resource Results}

\subsection{Proposal-Model Profiles and Paired Changes}\label{sec:proposal-profiles}
Table~\ref{tab:app-capacity-profile} expands Table~\ref{tab:resource-interventions}(b) with outcome and runtime profiles. Accurate-reference rates in these tables count expressions with any candidate reaching local $\jmetric\geq0.5$, over all expressions. The SAC variants in Table~\ref{tab:app-capacity-profile}(a) and (b) use 32 relevance-guided and 32 uniformly sampled frames, while the base runtime row in (b) uses 32 uniformly sampled frames. 

\begin{samepage}
\paragraph{30B-A3B uniform output states.} With uniform sampling, Base and SAC produce 778 and 772 outputs, with five parsing failures each and 10 versus 16 valid empty responses.

\paragraph{30B-A3B conditional recovery.}\label{sec:30b-recovery}
Table~\ref{tab:app-capacity-profile}(d) reports conditional recovery from the initial 32-uniform-frame pass. We retain its predictions and rerun the MLLM only for expressions without candidates, using 32 relevance-guided and 32 uniform frames with duplicates removed. The candidate limit remains three, with 1536 output tokens and frozen SAMTok/SAM3. Recovery adds five Base outputs (four parsing failures and one valid empty response) and three SAC outputs (all parsing failures), with no output recovered from the 16 valid empty candidate responses. All three recovered SAC outputs reach $\jfmetric\geq0.5$. The full-set gains are $0.361$ and $0.296$ percentage points for Base and SAC, with respective 95\% intervals $[0.002,0.804]$ and $[0,0.772]$. The interaction is $-0.065$ points ($[-0.650,0.559]$), using 20,000 paired video-cluster resamples. These results show limited additional recovery gains under this configuration. The mixed-sampling execution-failure repair leaves these uniform initial predictions and recovery results unchanged.
\end{samepage}

\begin{table}[!ht]
\setlength{\parskip}{0pt}
\centering
\caption{\color{black}Proposal-model profiles and crossed control-observation comparisons. (a) Reliability profiles under SAC. (b) Single-pass runtime breakdown. (c) Crossed comparison of proposal control and observation policy for 30B-A3B. (d) Conditional recovery at 30B-A3B.}
\label{tab:app-capacity-profile}
\small
\setlength{\tabcolsep}{2.4pt}

\textbf{\color{black}(a) Reliability profile}\par
\vspace{2pt}

\begin{adjustbox}{max width=\textwidth}
\begin{tabular}{lrrrrrrrrrrr}
\toprule

 &
\multicolumn{2}{c}{\textbf{Interfaces}} &
\multicolumn{3}{c}{\textbf{High-\jmetric{}}} &
\multicolumn{2}{c}{\textbf{Low-\jmetric{}}} &
\multicolumn{3}{c}{\textbf{\jfmetric{}}} &
\multicolumn{1}{c}{\textbf{Absent}} \\

\cmidrule(lr){2-3}
\cmidrule(lr){4-6}
\cmidrule(lr){7-8}
\cmidrule(lr){9-11}

\multirow{-2}{*}{\textbf{Model}} &
\textbf{Output cov.} &
\textbf{Acc. ref. $\uparrow$} &
\textbf{@70 $\uparrow$} &
\textbf{@85 $\uparrow$} &
\textbf{@90 $\uparrow$} &
\textbf{@30 $\downarrow$} &
\textbf{@50 $\downarrow$} &
\textbf{Median $\uparrow$} &
\textbf{Mean $\uparrow$} &
\textbf{Cov. $\uparrow$} &
\textbf{Recall $\uparrow$} \\

\midrule

4B + SAC &
89.41\% &
65.70\% &
53.59\% &
38.71\% &
31.65\% &
29.63\% &
36.95\% &
0.7772 &
0.6100 &
0.6583 &
\textbf{0.5887} \\

8B + SAC &
94.07\% &
71.63\% &
50.82\% &
37.70\% &
28.88\% &
30.26\% &
36.95\% &
0.7659 &
0.6114 &
0.6420 &
0.4799 \\

30B-A3B + SAC & \textbf{97.35\%} & \textbf{77.18\%} & \textbf{54.48\%} & \textbf{41.87\%} & \textbf{33.29\%} & \textbf{23.96\%} & \textbf{31.90\%} & \textbf{0.7988} & \textbf{0.6594} & \textbf{0.6736} & 0.5100 \\
\bottomrule
\end{tabular}
\end{adjustbox}

\vspace{3pt}

\textbf{\color{black}(b) Single-pass runtime breakdown}\par
\vspace{2pt}

\begin{tabular}{lrrrrr}
\toprule
\textbf{Model} &
\textbf{\shortstack{Four-GPU\\wall time (h)}} &
\textbf{\shortstack{Proposal\\GPU-h}} &
\textbf{\shortstack{SAMTok\\GPU-h}} &
\textbf{\shortstack{SAM3\\GPU-h}} &
\textbf{\shortstack{Total\\GPU-h}} \\
\midrule
4B + SAC &
\textbf{1.54} &
\textbf{1.94} &
\textbf{1.23} &
2.83 &
\textbf{6.01} \\
8B + SAC &
1.94 &
2.82 &
2.16 &
\textbf{2.54} &
7.52 \\
30B-A3B (Base) &
3.41 &
8.09 &
2.28 &
2.99 &
13.37 \\
\bottomrule
\end{tabular}
\par\smallskip{\scriptsize Cov. \jfmetric{} averages over expressions with outputs. The 4B row uses one pass. The 4B SAC + recovery configuration in Table~\ref{tab:operating-modes}(a) uses a different initial observation policy. See Table~\ref{tab:app-runtime} for its cost breakdown.}

\vspace{3pt}
\textbf{\color{black}(c) 30B-A3B control and observation policy}\par
\vspace{1pt}
{\footnotesize
\renewcommand{\arraystretch}{0.9}
\setlength{\tabcolsep}{2pt}
\resizebox{\textwidth}{!}{%
\begin{tabular}{llrrrrrrrrrcr}
\toprule
\multirow{2}{*}{\textbf{Control}} & \multirow{2}{*}{\textbf{Observations}} &
\multicolumn{2}{c}{\textbf{Interfaces}} & \multicolumn{3}{c}{\textbf{High-\jmetric{}}} &
\multicolumn{2}{c}{\textbf{Low-\jmetric{}}} & \multicolumn{3}{c}{\textbf{\jfmetric{}}} & \textbf{Absent} \\
\cmidrule(lr){3-4}\cmidrule(lr){5-7}\cmidrule(lr){8-9}\cmidrule(lr){10-12}
& & \textbf{Output cov.} & \textbf{Acc. ref. $\uparrow$} &
\textbf{@70 $\uparrow$} & \textbf{@85 $\uparrow$} & \textbf{@90 $\uparrow$} &
\textbf{@30 $\downarrow$} & \textbf{@50 $\downarrow$} &
\textbf{Full $\uparrow$} & \textbf{Cov. $\uparrow$} & \textbf{Full 95\% CI} & \textbf{Recall $\uparrow$} \\
\midrule
Base & 32 uniform & 98.11\% & 78.69\% & 54.85\% & 42.24\% & 31.90\% & 23.71\% & 31.53\% & 0.6669 & 0.6759 & $[0.6194,0.7136]$ & 0.4581 \\
Base & 32 + 32 mixed & 98.49\% & 78.06\% & 53.22\% & 40.48\% & 31.02\% & 23.83\% & 33.67\% & 0.6569 & 0.6635 & $[0.6096,0.7036]$ & 0.4354 \\
SAC & 32 uniform & 97.35\% & 77.43\% & 55.49\% & 41.99\% & 32.79\% & 25.35\% & 32.41\% & 0.6574 & 0.6716 & $[0.6078,0.7060]$ & 0.4512 \\
SAC & 32 + 32 mixed & 97.35\% & 77.18\% & 54.48\% & 41.87\% & 33.29\% & 23.96\% & 31.90\% & 0.6594 & 0.6736 & $[0.6148,0.7034]$ & 0.5100 \\
\bottomrule
\end{tabular}}}
\par\smallskip{\scriptsize Mixed sampling uses 32 relevance-guided and 32 uniformly sampled frames. Full-set metrics use all 793 expressions. Intervals use 10,000 paired video-clustered bootstrap resamples. Panel (c) includes paired reruns of the 23-expression mixed-sampling OOM union. Other records are unchanged.}

\vspace{3pt}
\textbf{\color{black}(d) 30B-A3B conditional recovery}\par\vspace{1pt}
{\footnotesize
\setlength{\tabcolsep}{5pt}
\begin{tabular}{llrrrr}
\toprule
\textbf{Control} & \textbf{Recovery} & \textbf{Outputs} & \textbf{Full \jfmetric{}} & \textbf{Cov. \jfmetric{}} & \textbf{Abs. rec.} \\
\midrule
Base & Off & 778/793 & 0.6669 & 0.6759 & 0.4581 \\
Base & On & 783/793 & 0.6705 & 0.6756 & 0.4581 \\
SAC & Off & 772/793 & 0.6574 & 0.6716 & 0.4512 \\
SAC & On & 775/793 & 0.6604 & 0.6721 & 0.4512 \\
\bottomrule
\end{tabular}}

\end{table}

\paragraph{30B-A3B crossed control-observation comparison.} We rerun both models on the same 23 expressions in the union of their original mixed-sampling out-of-memory failures, fixing sampled frames, the 1536-token output limit, pixel budget, and GPU mapping. Both models produce outputs for all 23 expressions without execution failures. The remaining 770 mixed-sampling records and both uniform runs are unchanged. The repaired mixed results contain 781 Base outputs, 11 valid empty responses, and one parsing failure, compared with 772 SAC outputs, 18 valid empty responses, and three parsing failures. Full-set evaluation assigns empty predictions to all expressions without outputs. Only valid empty responses count as model-declared abstention. This paired repair assesses sensitivity to execution failures and does not constitute a full hardware-matched rerun.

Table~\ref{tab:app-capacity-profile}(c) compares Base and SAC under uniform and mixed sampling on the same 793 expressions from 50 videos. Within each observation policy, the models receive identical sampled frames and prompt instructions. After the paired repair, the average SAC-minus-Base effect on full-set \jfmetric{} is $-0.0035$ (95\% CI $[-0.0160,0.0093]$), and the average mixed-minus-uniform effect is $-0.0040$ ($[-0.0143,0.0056]$). The full-set \jfmetric{} interaction is $+1.19$ percentage points ($[-0.40,2.80]$). For High-$\jmetric$@90, Low-$\jmetric$@30, and Low-$\jmetric$@50, the interactions are $+1.39$, $-1.51$, and $-2.65$ points, with respective CIs of $[-1.20,3.82]$, $[-4.09,1.13]$, and $[-5.03,-0.26]$. Each interaction is the SAC-minus-Base effect under mixed sampling minus that under uniform sampling. The mixed-policy full-set \jfmetric{} difference is $+0.24$ points ($[-1.31,1.77]$). All intervals use 10,000 paired video-cluster resamples, seed 20261109, and expression-weighted means. These are sensitivity estimates combining repaired mixed records with the original uniform runs.

Among the 619 expressions with an accurate Base reference under repaired mixed sampling, SAC retains an accurate reference for 583, produces an inaccurate reference for 31, returns no candidate for two, and has parsing failures for three. SAC gains an accurate reference on 28 expressions with inaccurate Base references and one with a Base parsing failure. These transitions yield 612 accurate SAC references over all 793 expressions.

\paragraph{4B-to-8B paired analysis.} Table~\ref{tab:app-capacity} gives the paired 4B-to-8B analysis with the same 32 relevance-guided and 32 uniformly sampled frames, top-3 candidate budget, frozen SAMTok and SAM3, up to three propagated references, and no additional proposal pass. The comparison changes both model size and its trained adapter. Small changes in the overall mean combine improvements on some expressions with regressions on others.

\begin{table}[!ht]
\centering
\caption{\color{black}On average, changing from 4B to 8B improves expressions with weak references and degrades expressions with strong references, leaving the overall mean nearly unchanged. SAMTok and SAM3 remain frozen. Intervals are paired bootstrap 95\% confidence intervals.}
\label{tab:app-capacity}
\small
\begin{tabular}{lrrr}
\toprule
\textbf{4B source condition} & \textbf{$N$} & \textbf{$\Delta$ final \jfmetric{}} & \textbf{95\% CI} \\
\midrule
No candidate & 84 & $+0.1197$ & $[+0.0252,+0.2117]$ \\
Best local IoU $<0.5$ & 188 & $+0.1178$ & $[+0.0814,+0.1547]$ \\
Best local IoU in $[0.5,0.7)$ & 54 & $-0.0358$ & $[-0.1025,+0.0239]$ \\
Best local IoU $\geq0.7$ & 467 & $-0.0624$ & $[-0.0866,-0.0393]$ \\
\midrule
All expressions & 793 & $+0.0014$ & -- \\
\bottomrule
\end{tabular}
\end{table}

\FloatBarrier
\subsection{Computational Cost Accounting}\label{sec:cost-accounting}
\label{sec:runtime-audit}
Table~\ref{tab:app-runtime}(a) sums worker runtimes for all 793 MeViS \texttt{valid\_u} expressions on NVIDIA RTX PRO 6000D GPUs under Ubuntu Linux, excluding CPU evaluation and profiling. GPU-hours measure aggregate device time. DsHmp uses author-reported timing, while other components use measured logs.

\begin{table}[!ht]
\setlength{\parskip}{0pt}
\centering
\caption{\color{black}Aggregate GPU-hours. (a) MeViS \texttt{valid\_u}: system totals and SAC-only stage costs. (b) Additional benchmarks. Ours in (a) includes a recovery increment. The stage shares apply to SAC-only.}
\label{tab:app-runtime}
\begin{minipage}[t]{0.46\linewidth}
\vspace{0pt}\centering
\footnotesize
\textbf{\color{black}(a) MeViS \texttt{valid\_u}}\par\smallskip
\setlength{\tabcolsep}{3pt}
\begin{tabular}{lrr}
\toprule
\textbf{System or stage} & \textbf{GPU-h} & \textbf{Share} \\
\midrule
\multicolumn{3}{l}{\textbf{Complete systems}} \\
Sa2VA-1B & 1.10 & -- \\
Sa2VA-4B & 1.15 & -- \\
DsHmp & 1.65 & -- \\
Veason-R1-3B & 2.95 & -- \\
VideoLISA-3.8B & 4.59 & -- \\
\rowcolor{oursblue}
Ours SAC-only & 10.67 & -- \\
\rowcolor{oursblue}
Ours & 12.38 & -- \\
Refer-Agent-9B & 40.66 & -- \\
\midrule
\multicolumn{3}{l}{\textbf{\color{black}Ours SAC-only stage breakdown}} \\
Target resolution & 2.32 & 21.7\% \\
Reference formation & 1.52 & 14.2\% \\
Video propagation & 6.83 & 64.0\% \\
\bottomrule
\end{tabular}
\end{minipage}\hfill
\begin{minipage}[t]{0.52\linewidth}
\vspace{0pt}\centering
\footnotesize
\textbf{\color{black}(b) Additional benchmarks}\par\smallskip
\setlength{\tabcolsep}{3pt}
{
\begin{tabular}{lrr}
\toprule
\textbf{Benchmark / model} & \textbf{GPU-h} & \textbf{\shortstack{Expr. /\\GPU-h}} \\
\midrule
MeViS \texttt{valid} & 10.73 & 208.39 \\
\rowcolor{baselineblue}
\scriptsize\ $\hookrightarrow$\ Sa2VA-4B & \scriptsize 2.78 & \scriptsize 804.32 \\
\rowcolor{baselinegray}
\scriptsize\ $\hookrightarrow$\ Refer-Agent-9B & \scriptsize 116.09 & \scriptsize 19.26 \\
MeViSv2 \texttt{valid\_u} & 13.37 & 67.84 \\
\rowcolor{baselinegray}
\scriptsize\ $\hookrightarrow$\ Refer-Agent-9B & \scriptsize 97.12 & \scriptsize 9.34 \\
Long-RVOS test & 41.53 & 63.59 \\
ReVOS & 26.95 & 216.03 \\
ReasonVOS & 4.11 & 111.44 \\
\bottomrule
\end{tabular}}
\par\smallskip{\scriptsize\raggedright Values in (b) are GPU-hours. Expressions per GPU-hour divides the number of expressions $N$ in Table~\ref{tab:capabilities} by the reported GPU-hours. Ours on MeViS \texttt{valid} uses 32 uniform frames and one reference.\par}
\end{minipage}

\end{table}

The $6.01$ GPU-hour 4B control in Table~\ref{tab:app-capacity-profile}(b) uses one pass with 32 relevance-guided and 32 uniformly sampled frames. The 4B SAC + recovery configuration starts with 32 uniformly sampled frames: its cost combines the measured $10.67$ GPU-hour SAC-only pass with recovery time scaled to 227 of 793 expressions. The recovery increment is approximately $1.72$ GPU-hours ($16\%$), yielding the $12.38$ total in Table~\ref{tab:reliability}. The complete two-pass configuration was not timed directly. Stage shares use the SAC-only total. Refer-Agent uses $39.61$ proposal and $1.06$ SAM2 GPU-hours. Totals use unrounded measurements, so rounded entries may not sum exactly.

\endgroup
\clearpage
\section{Exact Proposal Prompts}
\label{sec:exact-prompts}
The following blocks reproduce the Direct, presence-checked, and evidence-first prompts summarized in Table~\ref{tab:app-prompts}. The referring expression, candidate limit, and sampled-frame index mapping are inserted at inference. The prompt text and output fields are reproduced exactly.

\subsection{Direct Target Proposal}\label{sec:prompt-direct}
\begin{Verbatim}
You are a candidate-frame proposer for referring video object segmentation.

Expression:
{expression}

Maximum candidate count:
{top_k}

Sample/frame index table:
{frame_index_table}

Use only the supplied frames. Find the object described by the expression and select the easiest frame or frames for single-image segmentation. Do not perform an explicit evidence-sufficiency analysis. Do not invent frame indices. Return no more than {top_k} candidates. If no supplied frame contains a plausible target, return an empty candidate list. Each candidate prompt must describe only what is visible in that frame and must distinguish nearby similar objects.

Return valid JSON only:
{
  "schema_version": "paper_direct_target",
  "target_visible_in_sampled_frames": true,
  "sampled_evidence_confidence": "high | medium | low",
  "target": {
    "head": "",
    "category": "",
    "cardinality": "single | multiple | group | uncertain",
    "scope": "whole_object | object_part | group | uncertain",
    "attributes": [],
    "expected_mask_target": "",
    "context_objects_to_avoid": [],
    "target_scope_note": ""
  },
  "target_identity_summary": "",
  "candidate_frames": [
    {
      "rank": 1,
      "sample_index": 0,
      "frame_index": 0,
      "single_frame_segmentation_prompt": "Segment the target. Do not segment nearby distractors."
    }
  ],
  "failure_reason": null
}

When candidate_frames is empty, set target_visible_in_sampled_frames=false and provide a non-empty failure_reason. When it is non-empty, set target_visible_in_sampled_frames=true. The maximum candidate count is a hard limit.
\end{Verbatim}

\clearpage
\subsection{Presence-Checked Proposal}\label{sec:prompt-presence}
\begin{Verbatim}
You are a target-presence verifier and candidate-frame proposer for referring video object segmentation.

Expression:
{expression}

Maximum candidate count:
{top_k}

Sample/frame index table:
{frame_index_table}

Use only the supplied frames. First decide whether the referred target is visibly supported by the observations. Category resemblance alone is not sufficient when the expression identifies one instance among similar objects. If the target is not supported, abstain instead of guessing. If it is supported, select up to {top_k} distinct, easy-to-segment candidate frames. Do not invent frame indices or copy the same frame under different ranks. Each candidate prompt must be image-local and must state what to segment and what important nearby objects to exclude.

Return valid JSON only:
{
  "schema_version": "paper_presence_checked",
  "target_visible_in_sampled_frames": true,
  "sampled_evidence_confidence": "high | medium | low",
  "target": {
    "head": "",
    "category": "",
    "cardinality": "single | multiple | group | uncertain",
    "scope": "whole_object | object_part | group | uncertain",
    "attributes": [],
    "expected_mask_target": "",
    "context_objects_to_avoid": [],
    "target_scope_note": ""
  },
  "target_identity_summary": "",
  "candidate_frames": [
    {
      "rank": 1,
      "sample_index": 0,
      "frame_index": 0,
      "single_frame_segmentation_prompt": "Segment the target. Do not segment nearby distractors."
    }
  ],
  "failure_reason": null
}

When evidence is insufficient, set target_visible_in_sampled_frames=false, return candidate_frames=[], and provide a non-empty failure_reason. The maximum candidate count is a hard limit, not a requirement to fabricate candidates.
\end{Verbatim}

\clearpage
\subsection{Evidence-First Proposal}
\begin{Verbatim}
You are an evidence-first target interpreter and temporal seed-candidate proposer for referring video object segmentation.

Expression:
{expression}

Maximum candidate count:
{top_k}

Sample/frame index table:
{frame_index_table}

Use only the supplied frames. Apply the following procedure before emitting candidates:
1. Resolve the grammatical target, cardinality, whole/part/group scope, and important distractors.
2. Identify the motion, interaction, relation, disappearance/reappearance, or other evidence that distinguishes the expression from a category-only match.
3. Decide whether the observations sufficiently support the referred target. If not, abstain instead of guessing.
4. Partition the observed target appearances into distinct visibility episodes. A disappearance followed by reappearance or a shot discontinuity starts a new episode.
5. Emit up to {top_k} distinct candidates. Cover different supported visibility episodes before adding another frame from an already covered episode. Never fabricate a candidate merely to reach the maximum.
6. Each candidate prompt must be image-local: describe only visible attributes and relations in that frame, and explicitly exclude important nearby distractors.

Return valid JSON only:
{
  "schema_version": "paper_evidence_first_episode",
  "target_visible_in_sampled_frames": true,
  "sampled_evidence_confidence": "high | medium | low",
  "target": {
    "head": "",
    "category": "",
    "cardinality": "single | multiple | group | uncertain",
    "scope": "whole_object | object_part | group | uncertain",
    "attributes": [],
    "expected_mask_target": "",
    "context_objects_to_avoid": [],
    "target_scope_note": ""
  },
  "target_identity_summary": "",
  "evidence_summary": "",
  "visibility_episodes": [
    {
      "episode_id": "episode_1",
      "sampled_start_index": 0,
      "sampled_end_index": 0,
      "identity_evidence": ""
    }
  ],
  "candidate_frames": [
    {
      "episode_id": "episode_1",
      "rank": 1,
      "sample_index": 0,
      "frame_index": 0,
      "single_frame_segmentation_prompt": "Segment the target. Do not segment nearby distractors."
    }
  ],
  "failure_reason": null
}

When evidence is insufficient, set target_visible_in_sampled_frames=false, return visibility_episodes=[] and candidate_frames=[], and provide a non-empty failure_reason. The maximum candidate count is a hard limit.
\end{Verbatim}

\end{document}